\documentclass[twoside,11pt]{article}
\usepackage{amsmath,booktabs,array}
\usepackage[preprint]{jmlr2e}
\hypersetup{pdftitle={The Information Cost of Finite-Alphabet Policy Evaluation},pdfauthor={Kourosh Shahnazari}}
\newcommand{\E}{\mathbb E}
\newcommand{\R}{\mathbb R}
\newcommand{\D}{\mathcal D}
\newcommand{\Var}{\operatorname{Var}}
\newcommand{\eps}{\varepsilon}
\newcommand{\opt}{B_*}
\newcommand{\fix}{\mathsf{fix}}
\newcommand{\free}{\mathsf{free}}
\newcommand{\Ind}{\mathbf 1}
\newcommand{\abs}[1]{\lvert #1\rvert}
\newcommand{\norm}[1]{\lVert #1\rVert}


\renewenvironment{proof}{\par\noindent\textbf{Proof}\quad}{\unskip\nobreak\hfill\BlackBox\par\smallskip}
\def\extendedversion{}
\begin{document}
\title{The Information Cost of Finite-Alphabet Policy Evaluation}
\author{\name Kourosh Shahnazari\\ \addr Sharif University of Technology}
\ShortHeadings{The Information Cost of Finite-Alphabet Policy Evaluation}{Shahnazari}
\maketitle
\thispagestyle{empty}
\begin{abstract}
What must an experiment retain when outcomes arrive after the data used to choose actions have expired? We study policy comparisons from pooled counts of a finite label assigned before each binary outcome. A policy minimizing variance with complete records can force a larger alphabet than a policy designed for the available storage. We prove a one-bit lower bound for arbitrary measurable contexts and all estimators, including biased nonlinear rules. In a two-step experiment with 100,000 observations, the full-record optimum requires three labels at a scaled mean squared error ceiling of four. Equal allocation requires only two. At a tighter relative tolerance of $1/64$, a family with $b$ rare branches requires exactly $2b+3$ labels at sufficiently large finite samples, while moving at most $1/512$ of the occupancy mass reduces the minimum to five. We bound the frozen minimum to within two labels at every sample size. We also characterize unbiased identification under transition uncertainty and derive trace-risk rates for simultaneous comparisons at fixed rank. On over one million held-out recommendation impressions, allocating unused four-bit codes across item tiers reduced conditional encoding variance by about 75\%. In six simulated environments, minimizing worst calibration regret improved protection on the specified model grid but could increase error outside it.
\end{abstract}

\section{Introduction}

A retailer sends an email today and measures purchases over the next two weeks \citep{hillstrom}. The customer attributes used for targeting may expire before the purchase window closes. A matching service can keep a short label with each pending outcome, join the two when the window closes, and release only counts by label and outcome. What must the label preserve to compare targeting policies?

\begin{figure}[ht]
\centering
\includegraphics[width=.97\linewidth]{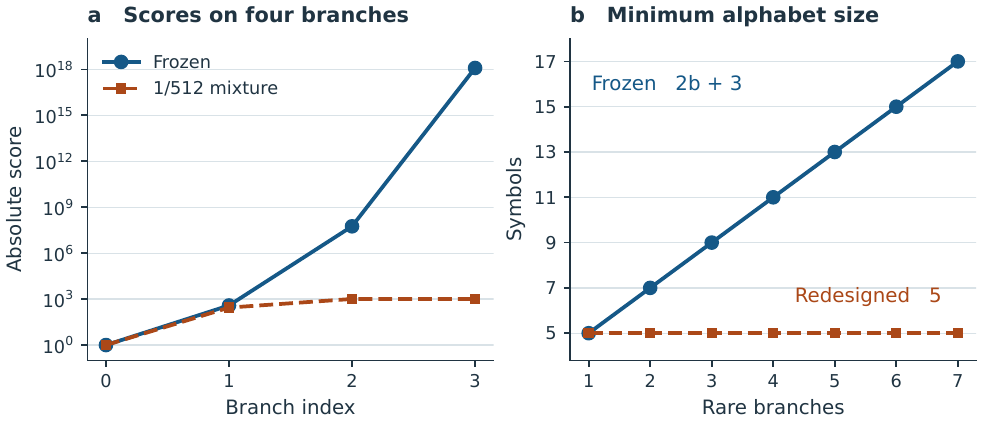}
\caption{Collection changes the scores that a label must represent. Left, magnitudes on the two-step construction with three rare branches. Mixing in $1/512$ of the target midpoint caps magnitudes at 1,024. Right, exact unbiased alphabet minima at relative tolerance $1/64$ (Corollary~\ref{cor:exact}).}
\label{fig:mechanism}
\end{figure}

The answer depends on what the experimenter can change. If every record survives, a good policy may visit a rarely reached branch much less often than the target policy would. Each visit then carries a large weight. A short label must represent that weight using the same decoding table as ordinary visits. A small change in collection can lower the required maximum weight while hardly changing full-record precision. Figure~\ref{fig:mechanism} illustrates this effect.

A second decision is whether to insist on unbiasedness. A large weight may occur so rarely that discarding its branch costs less than representing it. A useful lower bound must therefore apply to estimators that deliberately ignore, shrink or combine observations. We show that small worst-case error still forces approximate cellwise calibration. In a family of progressively rarer branches this condition counts the levels that no estimator can avoid. It also reveals long sample ranges where an omission rule is optimal.

The effect need not require extreme probabilities. Consider two routes to a decision, one certain and one reached a quarter of the time. The full-record optimum sends twice as many trials down the first route. At 100,000 observations, no one-bit code at that allocation meets a scaled squared-error ceiling of four. Equal allocation meets it with one bit (Corollary~\ref{cor:bit}). The converse uses only the mass and average score of two sets. It applies to measurable contexts and survives constraints that retain both allocations.

The same question arises when the comparison is uncertain. Several policies may share a record, or the dynamics used to choose the label may be inaccurate. We characterize the span of comparisons that a label can support and the precision cost of that span. With unknown dynamics, frequencies of the labels themselves can reveal information about the environment. This separates what one can estimate from a single fixed score from what becomes possible by combining counts across episodes. In fact, a single three-label channel can require exactly $s$ observations for unbiased identification across $s$ possible environments (Corollary~\ref{cor:poly}).

\begin{table}[ht]
\centering\small
\caption{Information available to the analyst. All rows use independent repetitions, a label generated before the outcome, and no per-record public random seed.}\label{tab:scope}
\begin{tabular}{@{}>{\raggedright\arraybackslash}p{.22\linewidth}>{\raggedright\arraybackslash}p{.30\linewidth}>{\raggedright\arraybackslash}p{.40\linewidth}@{}}\toprule
Setting&Criterion&Result\\\midrule
Known flow&Unbiased scalar estimate&Matching worst-case rates (Theorem~\ref{thm:rates})\\
Two signed events&Arbitrary estimator&One-bit converse (Theorem~\ref{thm:bit})\\
Rare branches&Arbitrary estimator&Finite-sample alphabet brackets (Theorem~\ref{thm:steps})\\
Uncertain reaches&One rule for all reaches&Exact separation (Theorem~\ref{thm:box})\\
Unknown kernels&Uniform unbiasedness&Prefix necessity for fixed scores and polynomial calibration for counts (Theorems~\ref{thm:prefix} and~\ref{thm:poly})\\
Shared comparisons&Unbiased joint estimation&Exact identification and fixed-rank trace rates (Theorems~\ref{thm:matrix} and~\ref{thm:vector})\\\bottomrule
\end{tabular}
\end{table}

Table~\ref{tab:scope} distinguishes the observation models. The common resource is the number of possible labels on a pending record. Once a label and reward have been matched, pooled counts suffice. The design table, calibration sample and external matching key have separate costs. We measure how those distinctions affect both error and storage.

\section{Related work and scope}

The resource here is a persistent label generated before the outcome. Three nearby problems change either the timing, the observed record or the objective (Table~\ref{tab:compare}). These distinctions matter even with one bit. A threshold chosen after seeing previous rewards can communicate information through its index, and a bit computed from a realized reward can encode a different statistic.

\begin{table}[ht]
\centering\small
\caption{Which information survives collection? The last column gives the quantity controlled in each comparison.}\label{tab:compare}
\begin{tabular}{@{}p{.29\linewidth}p{.34\linewidth}p{.30\linewidth}@{}}\toprule
Problem&Observation and design&Guarantee or criterion\\\midrule
Logging \citep{douglas,gupta}&Designed action law, retained treatments and responses&OPE error or test variance under information assumptions\\
Shared exploration \citep{study1,prisma}&Shared samples, known features in the linear setting&Simultaneous value accuracy with controlled sample size\\
Bandit minimax \citep{study10}&Logged actions and rewards, fixed behavior&Finite-sample risk including bias\\
Quantization \citep{asq,entropy}&Encoder sees the quantity to compress&Stochastic rounding error under level or entropy budgets\\
Sequential bits \citep{lau}&Threshold queries on realized samples&Mean accuracy under a moment bound\\
This experiment&Chosen occupancy, then private label, then sign&Minimum persistent alphabet for a risk ceiling\\\bottomrule
\end{tabular}
\end{table}

\paragraph{Policy comparison and allocation.}
\citet{wan} design exploration policies for safe bandit comparisons. \citet{revar} derive an oracle allocation for evaluating a policy on trees. \citet{narang} estimate deviations from a reference policy to reduce the sample complexity of tabular reinforcement learning. \citet{gupta} optimize counterfactual logging and variance controls for A/B tests. \citet{douglas} vary the information about rewards and targets available at design time. These formulations motivate our full-data comparator. In a freely sampled simplex, allocating mass proportional to $\abs{\Delta_i}$ makes all relevant absolute scores equal. The range penalty we study needs constraints on access. Our result concerns a fixed comparison with known flows, and confers neither a safety guarantee nor a bound for learning the transition model.

\paragraph{Information and quantization.}
Score bounds under communication constraints are classical tools \citep{barnes}. Ordinary dual quantization preserves the conditional mean \citep{dual,mart}. In particular, Proposition~2(b) in the preprint version of \citet{dual} bounds the ordinary compact-support error using support diameter. Part (a) instead bounds an extended error that permits projection outside the grid hull. That projection can change the conditional mean, which is forbidden by Equation~\eqref{eq:projection}. Fixed-law stochastic quantization admits exact dynamic programs \citep{zip,asq}. We use a weighted version as the comparator, giving it the full design distribution. Rapidly growing quantization ranges also appear in stochastic optimization \citep{ratq}. Entropy-constrained quantization \citep{entropy} and public-coin binary compression \citep{jiang} solve different communication problems. In our experiment a rare tag counts as a full symbol and the decoder has no per-record public randomness.

\paragraph{What the comparison isolates.}
Classical contrast design uses a signed convex hull \citep{elfving}. Under a null effect for untriggered units, trigger analysis can reduce variance \citep{deng}. Defensive sampling bounds importance weights through a mixture \citep{defensive}. Our analysis connects these ideas through the occupancy constraints. A bound for an arbitrary scalar distribution can be loose if that distribution cannot arise at an optimal allocation. Conversely, a bound for one allocation cannot establish what every optimum requires. We address both issues by characterizing a common moment constraint and constructing a process in which all optima agree on the relevant scores.

\paragraph{Several targets and finite samples.}
Shared collection is central to multi-policy evaluation \citep{study1,study2} and behavior search \citep{study17}. In linear contextual bandits \citet{prisma} share a regression fit across targets. We ask how many distinct vectors must remain after the context disappears. Workload-based estimation also factorizes queries through a channel \citep{study9}, and vector quantization uses convex representations to compress stochastic gradients \citep{study7}. Our rank result requires a converse for arbitrary count estimators. Our precision bound concerns a sequence of finite score laws induced by constrained sampling. Its exponent agrees with classical quantization, but the additional dependence on signal and range requires controlling which laws are attainable.
Minimax estimation of linear forms by convex programming \citep{study22} and the switch estimator in bandits \citep{study10} explain why biased procedures can help. We use a prior information bound to turn small estimation error into a necessary number of distinct decoding levels.

\paragraph{Model uncertainty.}
Conditional importance sampling \citep{study5}, multiple proposal mixtures \citep{study6} and doubly robust evaluation \citep{study19} provide ways to use trajectory information. In particular a tree-based variance bound can exploit the fact that states encode histories. Here different histories may reach the same cell. We ask when one fixed encoder must nevertheless reproduce their separate likelihood ratios. This differs from optimizing the sampling policy for uncertain dynamics \citep{study4}. We hold collection fixed in our model-selection comparison. We also separate the information in a visible coin \citep{study21} from the private randomness of a tagger.

\paragraph{Delayed observations.}
Conversion prediction can exploit partial statuses and observed delays \citep{chapelle,twice}. Identification under reward-dependent missingness can use future states as shadow variables \citep{wei}. Our basic experiment retains every matched sign but loses the state before matching. The loss of an outcome introduces a separate identification problem (Section~\ref{sec:system}).

\section{Statistical experiment}
\label{sec:model}

A finite-horizon Markov decision process has a known initial distribution $\rho$, finite state and action sets, horizon $H$, and transition kernels $P_t$. The policy may randomize. We pick a time uniformly from $\{0,\ldots,H-1\}$, independently of the trajectory and without revealing the selection to the controller. Write $i=(t,s,a)$ for the sampled cell and $d_i$ for its probability. With time included, the set of feasible occupancies is
\begin{equation}
 \begin{aligned}
 \D&=\{d\ge0:Fd=f\},\qquad \sum_a d_{0sa}=\rho_s/H,\\
 \sum_a d_{tsa}&=\sum_{u,a}P_{t-1}(s\mid u,a)d_{t-1,u,a}\quad(t>0).
 \end{aligned}
 \label{eq:flow}
\end{equation}
The balances define $F,f$. They follow from total probability. Conversely, normalizing each state-time action row gives a Markov policy. Assign an arbitrary action law on zero rows. Induction recovers $d$, so mixtures of feasible occupancies are executable.

The two target occupancies are $x,y$. Define $\Delta=x-y$ and $T=\norm{\Delta}_1/2$. Let $Y\in\{-1,1\}$ denote the delayed outcome. Its conditional mean given the sampled cell and any information used to tag it is $r_i$. All $r$ in the unit cube $[-1,1]^m$ are allowed, where $m$ counts cells. The parameter $\theta=\Delta^\top r$ is the per-step value difference. For cumulative value multiply by $H$. For a binary zero-one reward first encode it as a sign and divide the final contrast by two. When $T=0$, a constant zero estimate suffices.

\paragraph{Observation boundary.}
The experiment uses $n$ independent repetitions of the same reward-independent design. The logger may map the cell to a symbol $Z$ using private randomization. Equivalently it selects joint probabilities $J_{iz}$ with row sums $d\in\D$. Every such matrix is implementable by dividing its rows by their positive masses. All outcomes arrive. The decoder knows the design and receives only the counts of pairs $(Z,Y)$. No row index, shared coin, timing signal or missing-record flag is available. Delay motivates this restriction. Its distribution otherwise plays no role. A tag alphabet of size $K$ costs $\lceil\log_2 K\rceil$ fixed-width bits per record, in addition to the outcome. We do not charge the size of the known encoding table to each record.

\paragraph{Criterion.}
For each design we minimize $n\sup_r\Var_r(\widehat\theta)$ subject to $\E_r\widehat\theta=\theta$ for every $r$. We call the optimum the risk coefficient. It is also $n$ times the worst mean squared error under this restriction. For any fixed $J$ with column masses $p_z$, the coefficient is
\begin{equation}
 \min_{w:Jw=\Delta}\sum_z p_z w_z^2 .
 \label{eq:projection}
\end{equation}
Infeasibility means there is no unbiased estimator. Appendix~\ref{app:projection} proves this even for nonlinear estimators. The proof projects onto the signed counts at $r=0$. The attaining estimator averages $w_ZY$. Thus unbiased estimation requires the existence of a common score table having conditional mean $\Delta_i/d_i$. This is where exact unbiasedness restricts compression.

\section{Alphabet complexity}

With a full cell record, Equation~\eqref{eq:projection} gives the objective
\begin{equation}
 B(d)=\sum_{i:\Delta_i\ne0}\frac{\Delta_i^2}{d_i},\qquad
 \opt=\min_{d\in\D}B(d).
 \label{eq:full}
\end{equation}
A missing relevant cell gives infinite cost. Define $d_0=(x+y)/2$. Since $d_0\ge\abs{\Delta}/2$ componentwise, $B(d_0)\le4T$. Compactness and lower semicontinuity give a minimizer $d_*$. Strict convexity on relevant coordinates makes those probabilities identical across all minimizers. Let $s_i=\Delta_i/d_{*i}$, using zero whenever the numerator is zero, and $W=\max_i\abs{s_i}$. Cauchy--Schwarz gives $\opt\ge4T^2$.

Let $K_\fix$ denote the smallest alphabet attaining risk coefficient at most $(1+\eps)\opt$ with $d=d_*$. Zero-score cells can be pooled and their total mass is common to all minimizers. Let $K_\free$ be the corresponding minimum when $d$ can vary in $\D$. Both minima permit arbitrary real score levels and private randomization. Write $\mathcal K_\fix(\eps,\tau,U)$ and $\mathcal K_\free(\eps,\tau,U)$ for the respective suprema over all finite instances with $T\ge\tau$ and $W\le U$. The sizes of the state and action sets may grow. Logarithms are natural unless indicated.

\begin{theorem}[Worst-case alphabet size]\label{thm:rates}
For $0<\eps\le1/64$, $0<\tau\le1/4$ and $U\ge2$,
\begin{align}
 \mathcal K_\free(\eps,\tau,U)
    &=\Theta\big(\eps^{-1/2}\log(1/\tau)\big),\label{eq:free}\\
 \mathcal K_\fix(\eps,\tau,U)
    &=\Theta\big(\eps^{-1/2}\log(1/\tau)+\log\log(eU)\big).\label{eq:fix}
\end{align}
The constants are universal. The upper bound in Equation~\eqref{eq:free} needs only the occupancy $(1-\eps/8)d_*+(\eps/8)d_0$, at total variation distance at most $\eps/8$ from $d_*$.
\end{theorem}

The symbols $K_\fix$ and $K_\free$ refer to a fixed instance, while $\mathcal K$ denotes a worst case. The suprema in the theorem need not have the same worst instance. We prove a uniform upper bound and construct two different hard families. Exogenous contexts force fine resolution near zero. Controlled branches force additional levels far from zero when the policy is frozen.

\subsection{An induced moment bound and a constructive upper bound}

\begin{lemma}\label{lem:moment}
For every $v\in\D$, $\sum_i v_i s_i^2\le\opt$. Let $d=(1-\eta)d_*+\eta d_0$ and $z_i=\Delta_i/d_i$, with $0\le\eta<1$ and the same zero-numerator convention as for $s_i$. Then
\[
 B(d)\le\frac{\opt}{1-\eta},\qquad
 \sum_i d_i\abs{z_i}^3\le\frac{2\opt}{(1-\eta)^2}.
\]
If $\eta>0$, then $\max_i\abs{z_i}\le2/\eta$.
\end{lemma}
\begin{proof}
Only coordinates with nonzero contrast enter $B$, and all have positive mass at $d_*$. Hence the one-sided directional derivative of $B$ at $d_*$ towards $v$ is
$\opt-\sum_i v_i s_i^2$. It must be nonnegative. Evaluating at the target midpoint yields
\[
 \sum_i d_{*i}\abs{s_i}^3
 =\sum_i\abs{\Delta_i}s_i^2
 \le 2\sum_i d_{0i}s_i^2\le2\opt .
\]
The two moment bounds follow from $d\ge(1-\eta)d_*$. The range bound follows from $d\ge\eta\abs{\Delta}/2$.
\end{proof}

The lemma bounds the third moment even when the maximum score is unbounded across instances. It therefore permits wider intervals at large magnitudes. For a score $z$ between adjacent levels $a<b$, emit $b$ with probability $(z-a)/(b-a)$ and otherwise emit $a$. The extra second moment beyond $z^2$ is $(z-a)(b-z)$. This is minimal because the piecewise linear interpolation of the parabola on the codebook is convex. A point lying on a level incurs zero loss.

\begin{proof}\emph{Upper bounds in Theorem~\ref{thm:rates}.}
Use $\eta=0$ for the frozen case and $\eta=\eps/8$ otherwise. Construct a symmetric grid including zero. We describe its positive half and truncate each region at the maximum needed score. Write $M=16/\eps$. In a region with a width limit, divide each specified interval into the smallest number of equal subintervals meeting the limit.
\begin{enumerate}
\item From zero to $2T$ take widths at most $\sqrt{\eps}\,T$.
\item From $2T$ to 2 double the left endpoint $a$ of each interval to obtain its right endpoint, stopping at 2. Use widths at most $\sqrt{\eps}\,a/2$.
\item From 2 to $M$ double endpoints as before, stopping at $M$. Use widths at most $\sqrt{\eps}\,a^{3/2}/2$.
\item If any scores remain, start at $a=M$ and place the next level at $b=\eps a^2/8$, truncating the last interval at the maximum. Repeat until covered.
\end{enumerate}
On the first three regions the interpolation loss is at most one quarter of squared width. Summed against $d$, their respective losses are bounded by
$\eps T^2/4$, $\eps B(d)/16$ and $\eps\E_d\abs{z}^3/16$. In the last region the loss at a magnitude $u\in[a,b]$ is bounded by $bu\le\eps u^3/8$. Thus, using Lemma~\ref{lem:moment} and $4T^2\le\opt$, total excess divided by $\eps\opt$ is at most
\[
 \frac{\eta}{\eps(1-\eta)}+\frac1{16}
  +\frac1{16(1-\eta)}+\frac{3}{8(1-\eta)^2}<1.
\]
The first region takes $O(\eps^{-1/2})$ intervals. The second uses $O(\eps^{-1/2}(1+\log(1/T)))$. For the third, each dyadic interval takes at most $1+2/\sqrt{\eps a}$ subdivisions. The sum of $a^{-1/2}$ is bounded and $\log(1/\eps)=O(\eps^{-1/2})$. The mixture has no fourth region. For the frozen logger the transformed endpoint $\eps a/8$ starts at 2 and squares at each untruncated step. Reaching $W\le U$ takes $O(1+\log\log(eU))$ additional levels. Symmetry changes only constants.
\end{proof}

\subsection{A precision cost that survives redesign}

\begin{proof}\emph{Lower bound in Equation~\eqref{eq:free}.}
Use one time step. Let contexts $j$ have action-probability differences
$g_j=\tau(1+8\sqrt\eps)^j$ for consecutive integers starting at zero and stopping before $g_j>1$. Let $N$ be their number. Give context $j$ probability $p_j$ proportional to $g_j^{-2}$. The target probabilities of the positive action are $(1+g_j)/2$ and $(1-g_j)/2$. Hence $T=\sum_jp_jg_j\ge\tau$. Balanced actions minimize Equation~\eqref{eq:full}, giving $\opt=4\sum_j p_jg_j^2$ and $W\le2$.

Let $A$ be a random decoding level in any feasible design, and let $D_j$ denote the sign of the sampled action conditional on context $j$. Equation~\eqref{eq:projection} implies $\E[D_jA\mid j]=2g_j$ irrespective of behavior probabilities. Consequently
\[
 \E A^2-\opt=\sum_j p_j\E[(D_jA-2g_j)^2\mid j].
\]
The intervals $2g_j[1-2\sqrt\eps,1+2\sqrt\eps]$ are pairwise disjoint since $(1+8u)(1-2u)>1+2u$ for $0<u\le1/8$. If no magnitude of a level lies in the interval for $j$, the contribution is at least $4\eps$ times that context's share of $\opt$. All shares are equal. Thus at least $3N/4$ intervals must contain a magnitude. Since $N\ge\log(1/\tau)/(8\sqrt\eps)$, the claimed lower bound follows. It also applies to a frozen logger.
\end{proof}

\subsection{The cost of freezing an optimal policy}

\begin{proof}\emph{Additional lower bound in Equation~\eqref{eq:fix}.}
For an integer $b\ge1$, use a two-step process. At the start action $j\in\{0,\ldots,b\}$ reaches branch $j$ with probability $q_j$, otherwise a common sink. Define
\[
 \begin{gathered}
 q_0=1,\quad q_{j+1}=\frac{q_j^2}{(128b)^2},\\
 \alpha_0=\tfrac12,\quad\alpha_j=\tfrac1{2b}\quad(1\le j\le b).
 \end{gathered}
\]
Both targets choose the initial action according to $\alpha$. They take opposite actions at each reached branch and agree at the sink. Only branch actions carry contrast, with magnitude $\alpha_jq_j/2$ each. Thus $T=\sum_j\alpha_jq_j/2\ge1/4$. Extra actions can be present at the second step with zero target probability.

For initial probabilities $h_j$, splitting branch visits equally between the relevant actions minimizes full risk. The resulting coefficient is $2\sum_j\alpha_j^2q_j/h_j$. By Cauchy--Schwarz the unique optimal initial allocation and risk are
\[
 S=\sum_j\alpha_j\sqrt{q_j},\quad h_j=\alpha_j\sqrt{q_j}/S,\quad
 \opt=2S^2\le2.
\]
Although the targets choose an initial branch with probability $\alpha_j$, the optimal logger discounts that probability by a factor proportional to $\sqrt{q_j}$. The required conditional means on the two actions are $\pm r_j$ with $r_j=2S/\sqrt{q_j}$.

Let $I_j=[r_j/2,64b/q_j]$. Suppose the frozen code has no level in $I_j$. On the positive cell, levels below $r_j/2$ supply at most half the required moment. The rest contributes at least
\[
 \frac{64b}{q_j}\,\frac{\alpha_jq_j}{4}\ \ge\ 8
\]
to the unconditional second moment. This exceeds $(1+\eps)\opt$. Apply the same argument with signs reversed. Since $r_{j+1}/2=128bS/q_j>64b/q_j$, all intervals of like sign are disjoint. At least $2(b+1)$ levels are required. The maximum score is $W=2S(128b)^{2^b-1}$. For sufficiently large $U$, taking $b=\lfloor\frac12\log_2\log_2 U\rfloor$ ensures $W\le U$, since $2^b\log(128b)=o(\log U)$. The first lower bound absorbs bounded $U$. The maximum of the two lower bounds dominates half their sum.
\end{proof}

The range construction has $T$ bounded away from zero even as new branch probabilities become extremely small. The logger's adverse score scales are therefore compatible with a substantial target difference for some rewards. At the same time the branch probabilities decay so rapidly that the lower bound is primarily a statement about retaining exact unbiasedness.

\subsection{An exact finite separation}

The preceding family also gives a comparison without hidden constants. For any feasible weights, let $A=w_Z$ and let $I$ be the sampled cell. The moment equations imply the decomposition
\begin{equation}
 \E A^2-\opt=B(d)-\opt+\E[(A-z_I)^2],\qquad z_i=\Delta_i/d_i.
 \label{eq:excess}
\end{equation}
Indeed $\E[A\mid I]=z_I$ almost surely. Both terms on the right are nonnegative.

\begin{corollary}\label{cor:exact}
For every integer $b\ge1$ in the two-step construction, at $\eps=1/64$ we have $K_\fix=2b+3$ and $K_\free=5$. The mixture $(1-\eta)d_*+\eta d_0$ with $\eta=1/512$ attains the latter minimum.
\end{corollary}
\begin{proof}
The first step has mass $1/2$ and score zero. By Equation~\eqref{eq:excess}, a level must lie strictly between $-1/2$ and $1/2$ since the permitted excess is $\opt/64<1/32$. For the frozen logger this is additional to the $2(b+1)$ levels already required, since $r_0/2=S>1/2$. Sending the distinct scores attains $2b+3$.

Now allow arbitrary behavior, writing $u_j$ for its initial probabilities. As $S\le(1+1/128)/2$, any qualifying code satisfies $\E A^2\le(65/64)2S^2<0.52$. Define $D$ to be $+1$ and $-1$ on the two relevant actions at branch zero, respectively, and zero elsewhere. The moment equations give $\E[AD]=1/2$. Since $\E D^2\le u_0/2\le1/2$,
\[
 \E[(A-D)^2]<0.02 .
\]
Each event $D=\pm1$ has probability greater than $0.1$ by Cauchy--Schwarz, since each carries an absolute signed moment of $1/4$. Thus each of $1,-1$ must have a level strictly within $1/2$, separate from the central level.

Finally, if every level were at most 3, the positive cell on each branch $j\ge1$ would require $\alpha_jq_j/2\le3u_jq_j/2$. Summing gives $u_0\le5/6$. But Cauchy--Schwarz applied to $A,D$ gives $\E A^2\ge 1/(2u_0)\ge3/5$, a contradiction. Reversing signs forces a level below $-3$ as well. This proves the five-symbol lower bound.

For the mixed logger put $h'_j=(1-\eta)h_j+\eta\alpha_j$. Its branch magnitudes are
\[
 R_j=\frac{2\alpha_j}{h'_j}
     =\frac{2}{(1-\eta)\sqrt{q_j}/S+\eta}.
\]
Use the five levels $0,\pm R_0,\pm R_b$. The magnitudes increase with $j$, so every score is bracketed. For $b=1$ compression is exact. For $b\ge2$ interpolation incurs loss at most $R_jR_b$ on branch $j\ge1$. Weighting by branch mass $h'_jq_j/2$ and using $q_{j+1}\le q_j/4$ gives total compression loss at most
\[
 R_b\sum_{j=1}^b\alpha_jq_j\le (2/\eta)\frac{2q_1}{3b}
 =\frac{1}{24b^3}\le\frac{1}{192}.
\]
Since $\opt\ge1/2$, Lemma~\ref{lem:moment} bounds the relative excess including the policy change by $1/511+1/96<1/64$.
\end{proof}

\section{How many levels can bias save?}\label{sec:finite}

We now allow every estimator of the counts, using worst mean squared error (MSE) multiplied by $n$. We keep the benchmark $\opt$ fixed. This is the best full-record \emph{unbiased} coefficient. A biased procedure can fall below it. The question is whether such a procedure can dispense with representing a rare event altogether.

\subsection{Two certificates for arbitrary estimators}

Write $P=\mathrm{diag}(p)$ after removing zero columns and $G=JP^{-1}J^\top$. For a scalar query $c$ let $\mathcal R_n$ be its minimax MSE at fixed $J$.
\begin{theorem}\label{thm:psi}
With $\kappa=8/27$,
\begin{align*}
 \kappa\Psi\le\mathcal R_n\le\Psi,\qquad
 \Psi&=\min_w\{w^\top Pw/n+\norm{c-Jw}_1^2\}\\
 &=\sup_{u\ne0}\frac{(c^\top u)^2}{\norm{u}_\infty^2+n u^\top G u}.
\end{align*}
\end{theorem}
\begin{proof}
The signed average has risk $w^\top Pw/n-(r^\top Jw)^2/n+(r^\top(Jw-c))^2$. Drop the negative term. The conjugate representation of squared one-norm is the supremum of $2u^\top(c-Jw)-\norm u_\infty^2$. There is no duality gap since both convex costs are finite continuous on their spaces. Minimizing the quadratic gives $w=nP^{-1}J^\top u$. Optimizing the scale of $u$ yields the quotient.

Normalize the denominator to one, write $h=\norm{u}_\infty^2$ and $t_z=(J^\top u)_z/p_z$. Then $t_z^2\le h$ and $\sum_zp_z t_z^2=(1-h)/n$. Under the two means $\pm\gamma u$, $\gamma^2=2/3$, the one-observation affinity $\rho$ satisfies
\[
 1-\rho=\sum_zp_z\frac{\gamma^2 t_z^2}{1+\sqrt{1-\gamma^2 t_z^2}}
 \le\frac{\gamma^2(1-h)}{n(2-h)}\le\frac{\gamma^2}{2n},
\]
since $\sqrt{1-\gamma^2 h}\ge1-h$. Give the signs equal prior weight. If $m$ is the posterior mean of the sign, integrating $\sqrt{1-m^2}$ against the mixture cancels its denominator and gives the product affinity $\rho^n\ge1-\gamma^2/2$. Jensen's inequality therefore bounds the expected posterior variance of the query below by
$\gamma^2(c^\top u)^2(1-\gamma^2/2)^2$. This Bayes bound holds for every estimator, including randomized ones.
\end{proof}

For the full covered log set $s_i=c_i/d_i$. The minimizing surrogate clips magnitudes at the unique solution $t=n\sum_i d_i(|s_i|-t)_+$. Indeed, projection of weights onto the segments from zero to $s_i$ decreases both costs. On each segment differentiation in the magnitude gives $2d_i(|w_i|/n-\norm{c-Jw}_1)$. The endpoint conditions give the formula, unique by monotonicity. This optimizes an upper bound. For one observed sign and $c=1$, the surrogate at $n=1$ is $1/2$ whereas half the sign has constant risk $1/4$.

More generally, if $|c_i|=A d_i$ for all cells with $A>0$, a binary tag recording the sign of $c_i$ is minimax even against the full log at this $d$. Multiplying the outcome by that sign gives an independent sign of mean $c^\top r/A$ per episode. Scale their sum by $A/(n+\sqrt n)$ to obtain constant risk $A^2/(1+\sqrt n)^2$ by adding variance and squared bias. On the submodel $r_i=t\,\operatorname{sign}(c_i)$ the cells are ancillary given the transformed signs. A beta prior with both parameters $\sqrt n/2$ on $(1+t)/2$ gives precisely this posterior mean by binomial conjugacy. Hence the constant risk equals the Bayes lower bound.

To count labels at a ceiling close to $\opt$, a constant-factor bound alone is too coarse. We need a certificate that approaches the unbiased second moment.
\begin{lemma}[Approximate calibration]\label{lem:prior}
For an $m\times q$ query matrix $C$ and squared Euclidean loss, every estimator of $C^\top r$ with scaled worst MSE at most $B$ implies, for every $0<a<1$, the existence of a $K\times q$ matrix $W$ with
\[
 (1-a^2)\operatorname{tr}(W^\top PW)+
 \frac{na^2}{\pi^2}\norm{JW-C}_F^2\le B .
\]
\end{lemma}
\begin{proof}
Give each mean the independent density $\cos^2(\pi r_i/(2a))/a$ on $[-a,a]$. Let $S$ be the log gradient of the joint density of the data and parameter. Integration by parts gives $\E[(\widehat\theta-C^\top r)S^\top]=C^\top$ since the boundary density vanishes. The prior information is $\pi^2 I/a^2$ by integrating squared sine. The conditional score is centered, with per-observation information
\[
 J\,\mathrm{diag}\left(\frac{1}{p_z[1-((J^\top r)_z/p_z)^2]}\right)J^\top
 \preceq G/(1-a^2).
\]
Projecting the error onto $S$ and using inverse monotonicity thus gives a scaled Bayes lower bound $\operatorname{tr}(C^\top D^{-1}C)$ where $D=G/(1-a^2)+\pi^2 I/(na^2)$. This is exactly the minimum of the displayed objective, as substitution of $W=P^{-1}J^\top D^{-1}C/(1-a^2)$ into the normal equations and objective shows.
\end{proof}

\subsection{When can one bit suffice?}\label{sec:bit}

A directional prior controls the sum of absolute calibration errors. This matters when an event can be subdivided into many contexts, each with a small individual error.

\begin{lemma}[Directional calibration]\label{lem:dir}
For every scalar query and $0<a<1$,
\[
 n\mathcal R_n\ \ge\
 \min_w\left\{(1-a^2)w^\top Pw+\frac{na^2}{\pi^2}\norm{Jw-c}_1^2\right\}.
\]
\end{lemma}
\begin{proof}
On the line $r=t v$, $\norm v_\infty=1$, use the cosine-squared density of Lemma~\ref{lem:prior} for $t$. The derivative of the query is $c^\top v$. Integration by parts and Cauchy--Schwarz give the scaled lower bound
\[
 \frac{(c^\top v)^2}{v^\top Gv/(1-a^2)+\pi^2\norm v_\infty^2/(na^2)}.
\]
By homogeneity take the supremum over all nonzero directions. The conjugate calculation in Theorem~\ref{thm:psi}, with the two quadratic penalties rescaled, gives the minimum stated above.
\end{proof}

Consider any measurable record space with sampling law $d$, finite signed contrast measure $\Delta$ of total mass zero, and query $\int r\,d\Delta$ for unrestricted measurable sign means $|r|\le1$. This covers continuous contexts and treatment arms in a randomized experiment. Use the same measurable channel independently before each outcome, with only the label and sign observed. In particular, no context or random threshold accompanies a label.

\begin{theorem}[One-bit converse]\label{thm:bit}
Suppose two disjoint sets $E_+,E_-$ each have probability at least $m>0$ and
$\pm\Delta(E_\pm)\ge s\,d(E_\pm)$ for $s>0$. With at most two labels, every estimator has scaled worst MSE at least
\[
 \frac{s^2}{(1+\pi D/\sqrt n)^2},\qquad D=1+1/m.
\]
\end{theorem}
\begin{proof}
Restrict means to be constant on the two sets and their complement. The induced $J$ consists of joint set and label masses, and $c$ of the three signed masses. Zero sampling rows cause no problem. For any candidate $w$ in Lemma~\ref{lem:dir}, put $A=w_Z$ and $x=\norm{Jw-c}_1$. Then $|\E A|\le x$ by zero total contrast. The conditional means on the two sets force the largest supported level $H\ge s-x/m$ and the smallest $L\le-s+x/m$. For $s>Dx$ they straddle $\mu=\E A$, and a variable supported on two points satisfies $\Var(A)=(H-\mu)(\mu-L)$. Thus $\E A^2\ge(s-Dx)_+^2$ in all cases. Minimizing
$(1-a^2)(s-Dx)_+^2+na^2x^2/\pi^2$ over $x\ge0$ gives
$s^2/[1/(1-a^2)+\pi^2D^2/(na^2)]$. Set $a^2=\pi D/(\sqrt n+\pi D)$.
\end{proof}

For a covered contrast with bounded Radon--Nikodym derivative $\mathrm d\Delta/\mathrm d d$ and symmetric essential extremes $\pm S$, the optimal binary scaled risk converges to $S^2$. Apply the theorem to fixed tails above $S-\delta$ and below $-S+\delta$, let $n$ grow, then send $\delta$ to zero. Rounding the density to $\pm S$ with the correct conditional mean attains the upper bound. The zero contrast is trivial. This argument needs no continuity of either the reward function or the record distribution.

\begin{corollary}[A finite change in bit width]\label{cor:bit}
Use two branches with $\alpha_0=\alpha_1=1/2$ and reaches $1,q$ for $q=1/4$. At scaled MSE ceiling $4$ and every $n\ge100{,}000$, the minimum alphabet is three at the full-record optimum and two under redesign. This holds under any additional occupancy constraints retaining the full optimum and the equal allocation with equal action splits.
\end{corollary}
\begin{proof}
The full optimum assigns $h=1/(1+\sqrt q)=2/3$ to branch zero. Its score magnitudes are $1/h$ and $1/(1-h)$, with zero elsewhere. Each signed rare cell has mass $1/48$ and magnitude 3. Theorem~\ref{thm:bit} gives $9/(1+49\pi/\sqrt n)^2>4$. Rounding to adjacent levels in $\{-3,0,3\}$ costs $3\norm\Delta_1=15/8$ in second moment. At equal allocation round to $\pm2$, including fair randomization on neutral cells. Multiplying the decoded signed average by $\sqrt n/(1+\sqrt n)$ gives constant scaled risk $4n/(1+\sqrt n)^2$.

With one label, for any occupancy $d$, $\min_t\norm{\Delta-td}_1\ge\norm{\Delta}_1/2=5/16$ because either the positive or negative part cannot be matched. By linear programming duality the distance equals $\max_{d^\top r=0,\ \norm r_\infty\le1}\Delta^\top r$. A maximizer and its negative have identical laws and opposite targets. Their average scaled loss is at least $n(5/16)^2$.
\end{proof}

The ceiling here is deliberately looser than the full coefficient $9/8$. The gain is one bit per pending label with fixed-width storage. The next result asks how many levels survive a much tighter precision requirement.

\subsection{An alphabet bracket at every sample size}

Use the branch construction of Corollary~\ref{cor:exact}. Let $K_{\fix,n}$ and $K_{\free,n}$ denote minimum alphabets at scaled MSE ceiling $65\opt/64$ with arbitrary estimators. For $0\le j\le b$ define
\begin{align*}
 V_j&=2S\sum_{i\le j}\alpha_i\sqrt{q_i},&
 C_j&=\sum_{i>j}\alpha_i q_i,&
 D_j&=\left\lfloor\frac{65\opt/64-V_j}{C_j^2}\right\rfloor,\\
 N_0&=10^7,& N_j&=(1000b/q_j)^2\quad(j\ge1),&D_b&=\infty .
\end{align*}
The convention for $D_b$ replaces division by zero. The two thresholds answer different questions. $D_j$ is the last sample size for a particular omission rule. $N_j$ is a sufficient sample size to force every estimator to represent branches through $j$.

\begin{theorem}[Resolution of rare branches]\label{thm:steps}
For each $j$, $K_{\fix,n}=2j+3$ throughout $[N_j,D_j]$. Between $D_j$ and $N_{j+1}$, the minimum lies in $[2j+3,2j+5]$. Below $N_0$ it lies in $[1,3]$. Thus the upper and lower bounds differ by at most two labels for every $n$. In addition, $K_{\free,n}\le5$ always, with equality once $n\ge N_{\lceil b/2\rceil}$.
\end{theorem}
\begin{proof}
Retain the exact scores through branch $j$ and send zero on later branches. The second moment is $V_j$, since each branch has mass $h_iq_i/2$ and squared score $4S^2/q_i$. The maximum absolute bias is $C_j$. Set retained means to zero and omitted means to the signs of their contrasts to attain scaled risk $V_j+n C_j^2$. This gives the upper bounds through $D_j$. The unbiased mixture gives five for any $n$.

Apply Lemma~\ref{lem:prior} at $a=1/32$, $C=\Delta$. Write $A=w_Z$, $e=\E A^2$, $x=\norm{Jw-\Delta}_2$. Since $2S\le1+1/128$,
\[
 e+ n x^2/10240 < .517,\qquad x<74/\sqrt n .
\]
The first inequality uses $\pi^2<10$. For $n\ge10^7$ we have $x<.024$. Let $D$ be the signed action on the two relevant cells of branch zero and zero elsewhere. Its two signed events each have probability above $.09$ by Cauchy--Schwarz since each carries an absolute moment exceeding $.25-.024=.226$. Also $\E AD\ge .5-\sqrt2 x$ and $\E D^2\le1/2$. Consequently
\[
 \E(A-D)^2 < .017+2\sqrt2 x-976x^2
 \le .017+2/976 < .09/4 .
\]
Each of the three open half-radius neighborhoods of $-1,0,1$ must contain a distinct level, as $D=0$ has probability at least $1/2$.

Now suppose $n\ge N_j$ for $j\ge1$. On each rare branch $i\le j$, $x<.074 q_j/b\le .148\alpha_iq_i$. Thus the decoded moment in each required sign is at least $.35\alpha_iq_i$. At the frozen logger, the mass of that cell times $r_i/2$ equals $\alpha_iq_i/4$. Missing the signed interval of magnitudes $[r_i/2,64b/q_i]$ would therefore cost at least $64b(.35-.25)\alpha_i=3.2$ in second moment. These intervals are disjoint as in the unbiased proof and lie beyond magnitude $1.5$. This proves the lower bound $2j+3$.

With free initial probabilities $u_i$, if all levels were at most 3, then $3u_iq_i/2\ge .35\alpha_iq_i$ on each resolved rare branch. For $j\ge b/2$ this forces $3(1-u_0)\ge .175$. Yet $x<.001$ since $q_1\le 128^{-2}$, so $.498^2\le(\E AD)^2\le e u_0/2<.52(1-.175/3)/2$, a contradiction. Both outer signs are necessary.

Finally $C_j\le1.01 q_{j+1}/(2b)$ for $j<b$ by the reach recursion, so $D_j\ge\lfloor b^2/(40q_{j+1}^2)\rfloor$ since $\opt\ge1/2$. For $j\ge1$ this exceeds $N_j$ because $q_{j+1}/q_j\le128^{-4}$. For $j=0$ the same bound suffices at $b\ge2$ and direct substitution gives $D_0=12{,}747{,}264$ at $b=1$. Conversely $C_j\ge q_{j+1}/(2b)$ and $\opt<1$ imply $D_j<N_{j+1}$. These comparisons prove the interval claims.
\end{proof}

\begin{table}[t]
\centering\small
\caption{Certified frozen minima at tolerance $1/64$. Endpoints in scientific notation are rounded inward. A dash in the last column means no finite upper limit.}\label{tab:steps}
\begin{tabular}{rrrrr}\toprule
Rare branches & Last retained & Labels & From $n$ & Through $n$\\\midrule
1&0&3&$10^7$&12,747,264\\
1&1&5&$2.69\cdot10^{14}$&---\\
2&0&3&$10^7$&606,211,107\\
2&1&5&$1.72\cdot10^{16}$&$9.94\cdot10^{27}$\\
2&2&7&$3.17\cdot10^{35}$&---\\\bottomrule
\end{tabular}
\end{table}

The two-sided control in Table~\ref{tab:steps} locates the scale of an additional pair of levels up to universal factors in sample size. Those factors are large. At $b=2$, three labels meet the MSE ceiling at $n=4096$, even though exact unbiasedness at the frozen policy requires seven. The separation is most relevant when exact calibration is itself a requirement.

\subsection{Uniform finite-sample rates}
For fixed positive $\eps\le1/64$ and $\tau\le1/4$, let the worst-case counts in Theorem~\ref{thm:rates} instead allow arbitrary estimators at scaled MSE $(1+\eps)\opt$. Then the free count is of constant order and the frozen count is
\[
 \Theta_{\eps,\tau}\big(1+\log\log(e+\min\{U,n^{1/4}\})\big).
\]
Indeed, truncate the full-record scores above magnitude $L$ to zero. Lemma~\ref{lem:moment} bounds absolute bias by $2\opt/L^2$. Apply the frozen grid at tolerance $\eps/2$ to the retained scores only. Its excess bounds use upper moments and still apply. Taking $L=(8n\opt/\eps)^{1/4}$ gives the claim from above since $\opt\le4$. The adjustable unbiased upper bound and the trivial one-symbol lower bound suffice for the free count. For the other lower bound put $V=\min(U,n^{1/4})$ and for large $V$ take $b=\lfloor\frac12\log_2\log_2 V\rfloor$. Both $\log N_b$ and $\log W$ are $O(2^b\log(128b))=o(\log V)$. Thus the branch lower bound applies even at the smaller tolerance. Bounded $V$ needs only the trivial lower bound. This order statement does not single out a unique power inside a double logarithm.

\section{What must survive an unknown transition law?}\label{sec:unknown}

The previous lower bounds use one member of a model class. An upper bound that works without knowing the member needs a common implementation. We first exhibit a family admitting such an implementation, then characterize when a single signed decoder can work more generally.

\subsection{One design over a box of reach probabilities}

Replace the reach probabilities in Corollary~\ref{cor:exact} by $v_0=1$, $0\le v_i\le q_i$ for $i>0$. Write $B(v)=2(\sum_i\alpha_i\sqrt{v_i})^2$. The full-record optimum if $v$ were known is $B(v)$ by the same reciprocal allocation argument, ignoring zero reaches. For a fixed allocation $u$ and balanced splits, the two nonzero scores on branch $i$ are $\pm2\alpha_i/u_i$ whenever $v_i>0$. The unknown reach cancels. We can therefore implement the policy optimized at $q$ and its decoder without observing $v$. Its full-record cost is linear and nondecreasing in each $v_i$. The endpoint forces the worst-environment optimum $B(q)$ and the same allocation $h$ as before.

\begin{theorem}\label{thm:box}
Freeze collection at this worst-environment full-record optimum or allow any one policy chosen before sampling. Require a common procedure with scaled MSE at most $65 B(v)/64$ for every $v$. For unbiased estimation the respective minimum alphabets are $2b+3$ and five. The same holds for arbitrary estimators when $n\ge N_b$.
\end{theorem}
\begin{proof}
The endpoint lower bounds apply. Use the same frozen exact scores or five-level mixture as at $q$. For $b\ge2$,
$2S\le1+1.01/(128b^2)$ by summing the geometric majorant of the rare square roots. The mixed full cost is at most $(512/511)B(q)$ by comparing denominators. Rounding adds at most $1024\sum_{i>0}\alpha_i q_i\le1.01/(32b^3)$ as in the corollary. Since $B(v)\ge1/2$, the ratio for either implementation is bounded by
\[
 \frac{512}{511}\left(1+\frac{1.01}{128 b^2}\right)^2+
 \frac{1.01}{16b^3}<65/64
\]
by substitution at two and monotonicity. For $b=1$ neither code incurs rounding error. Set $z=\sqrt{v_1}/(1+\sqrt{v_1})$. For either allocation the ratio $(1-z)^2/u_0+z^2/u_1$ is convex on $[0,1/129]$. The right endpoint costs at most $512/511$ and the left at most $(129/128)(512/511)$, both below the ceiling.
\end{proof}
For the common, weaker ceiling $65B(q)/64$, all intermediate frozen brackets also persist because the retained second moment and omitted mass are both maximal at $q$.

\subsection{Uniform calibration for a fixed decoding rule}

Let a prefix $h$ end with the action at the sampled time. The encoder must act by then. Policies may use observed histories. For each of $l$ targets let $L_j(h)$ be the product of its conditional action probabilities. Let $L(h)$ be the corresponding logging likelihood after integrating private policy randomness. Policies, initial law and encoder are common across environments. For task coefficients $F_j\in\R^q$ define $D(h)=\sum_j L_j(h)F_j$. Here $F_j$ denotes a task vector, distinct from the flow operator. Reward means remain cell-specific, even when histories merge.

\begin{theorem}[Prefix necessity]\label{thm:prefix}
Assume at least two states in each successor layer. The possible time-dependent kernels contain an open set relative to the product of all transition row simplices. An average of fixed vectors $Y w_Z$ is unbiased for the specified combinations of target values over every kernel and reward law if and only if, on every prefix with positive initial mass,
\[
 L(h)\E[w_Z\mid h]=D(h).
\]
The left side is zero for a zero logging likelihood. Under coverage, the minimum alphabet over such encoders is one plus the affine dimension of the vectors $D(h)/L(h)$ on positive prefixes.
\end{theorem}
\begin{proof}
Conditional on a path, common transition factors cancel from the private randomization law. Define the conditional expectation using that law even on a prefix that a particular kernel cannot reach. At a fixed sampled cell, multiply the coefficient of its reward mean in the bias by $H$. This gives the sum over prefixes ending there of
\[
 \rho(s_0)\prod_{k<t}P_k(s_{k+1}\mid s_k,a_k)
       \big(L(h)\E[w_Z\mid h]-D(h)\big).
\]
All these sums must vanish since the reward means vary independently. Eliminate the last entry in each stochastic row by normalization. Each sum is a polynomial vanishing on an open set, hence identically zero by repeated univariate uniqueness. Evaluate at a deterministic kernel. For one desired path, at each earlier time send only its specified state-action pair to its next state. Send every other pair to a different state. Backtracking from the terminal cell now forces every preceding pair, so just the desired path contributes. Its initial factor is positive. At the initial time no backtracking is needed. The converse follows by summation. Finally every ratio lies in the convex hull of the levels, while a finite set in affine dimension $k$ fits in a simplex with $k+1$ vertices by enclosing a coordinate cube. Barycentric sampling suffices.
\end{proof}

For the equal episode mixture of two policies, the scalar contrast score is $S=2(L_1-L_2)/(L_1+L_2)$. Update posterior assignment probabilities after each observed action by multiplying by the respective action probabilities and normalizing. This needs one accumulator per policy and access to each policy's state. No transition probability is required. With general positive assignment probabilities $\lambda_j$ and posteriors $b_j$, use $\sum_j b_j F_j/\lambda_j$. This is the conditional expectation of the assignment score given the prefix. Conditioning again on the sampled cell gives the known-model cell score. Both projections reduce second moments in positive semidefinite order by the expected conditional covariance, with equality precisely when the projected variable is already measurable.

For a fixed grid, adjacent stochastic rounding minimizes second moment for every environment simultaneously under Theorem~\ref{thm:prefix}. With $x=|S|/2$, interpolation on $0,\pm2$ costs $x$ relative to assignment second moment four. Its expectation equals the average prefix-law total variation by cancellation against the mixture density. The grid $\pm2,\pm2/3$ costs $\max(1/9,4x/3-1/3)$ in the same units. It adds at most $1/9$ to $x^2$ by the interval product formula. Four levels lose to three when $x<1/9$. Both cost two fixed bits versus one for assignment. For either unbiased grid the scaled variance subtracts the squared target from the unnormalized second moment.

Consider opposite first actions, a common next state independent of action, identical second actions and horizon two. At this model a cell score can vanish at the second time. For a fixed equal episode mixture its optimum coefficient is two. Over any full-dimensional neighborhood of the model, uniform calibration instead forces magnitudes two at both times and costs four at the same model. Under the structural restriction that the next state is action-independent, the zero second score works throughout. This explains why the box result does not extend by continuity to unrestricted perturbations.

\subsection{Nonlinear estimation when the tag frequencies reveal the model}

The prefix theorem concerns fixed scores. A count estimator can also learn from how often each label occurs. The next criterion identifies precisely the extra freedom this creates. Write $J_\nu,p_\nu,C_\nu$ for the channel, its label marginal and the target matrix in environment $\nu$. Allow zero columns and keep a common label set.
\begin{theorem}[Polynomial calibration]\label{thm:poly}
At sample size $n$, a single arbitrary estimator is unbiased in all environments and over the full reward cube if and only if there is a $K\times q$ matrix of polynomials $W(p)$ of total degree at most $n-1$ satisfying
\[
 J_\nu W(p_\nu)=C_\nu\qquad\text{for every }\nu .
\]
When the marginal is common, fixed scores suffice and can match or improve the original estimator's worst trace risk in each environment.
\end{theorem}
\begin{proof}
Symmetrize the estimator and average out its external randomness. In the product probability of an ordered sample differentiate one factor with respect to a reward mean at zero. The other $n-1$ factors each contribute $p_z/2$. Consequently row $z$ of $W$ can be taken as $n/2$ times the expected difference of estimator outputs when the first observation is $(z,+1)$ versus $(z,-1)$, drawing all other labels from $p$ with independent fair signs. This polynomial has degree at most $n-1$. The product rule and symmetry give the required equality, even for zero columns by assigning arbitrary finite outputs on impossible samples.

Conversely, estimate each monomial $\prod_{j=1}^k p_{z_j}$ by the product of the corresponding label indicators on $k$ distinct observations other than the first. Multiply the resulting row for the first label by the first sign. Independence proves unbiasedness. Average over permutations to use only counts. At common $p$ the derivative weights equal the zero-mean projection weights of Appendix~\ref{app:projection} by conditioning on each first pair. Projection proves the risk statement.
\end{proof}

The argument uses the polynomial structure of multinomial expectations \citep{hoeffding}. For a finite family with $s$ distinct marginals, simultaneous solvability of the linear equations within each equal-marginal group suffices once $n\ge s$. Choose a linear functional separating the distinct marginals by avoiding finitely many hyperplanes and interpolate group solutions by univariate Lagrange polynomials. Necessity of group solvability holds at every $n$. This is an identification guarantee only.

\begin{corollary}[Exact sample requirement for identification]\label{cor:poly}
For every positive integer $s$ there is a family of $s$ two-step environments and one fixed three-label channel for which a common unbiased estimator exists if and only if $n\ge s$.
\end{corollary}
\begin{proof}
For the construction take horizon two. At the first time both targets take the same action and reach a designated state with probability $v$ ranging over $s$ distinct points in $(0,1)$. They take opposite actions there and agree elsewhere. The logger chooses that first action with probability one half and otherwise takes an action reaching the state surely. Split the two final actions equally. Send positive and negative tags there and zero elsewhere. The positive and negative tag masses are $(1+v)/8$ each. The corresponding contrast entries are $\pm v/2$. By Theorem~\ref{thm:poly} the positive score must equal $4v/(1+v)$ at all $s$ points. Since every marginal is affine in $v$, this requires a polynomial $P(v)$ of degree at most $n-1$. The polynomial $(1+v)P(v)-4v$ has degree at most $n$ and is nonzero at $-1$. Having $s$ roots forces $n\ge s$. Conversely the distinct marginals permit interpolation at $n=s$ and the same polynomial works thereafter.
\end{proof}
For two environments, two observations suffice even though no fixed scores work. If instead $v$ varies over an interval, the required rational function cannot equal a polynomial in the affine marginal on that interval. Multiplying by $1+v$ and evaluating the polynomial identity at $-1$ gives a contradiction for every finite $n$.

\section{A shared alphabet for several policies}\label{sec:vector}
A single campaign may support several comparisons. Let $C$ be an $m\times q$ matrix with rows $c_i$, and estimate $C^\top u$ for a reward vector $u\in[-1,1]^m$. We now reserve $r$ for the rank of $C$. For the identification problem the channel and environment are fixed and known. We subsequently optimize over channels. Define $P,G$ as in Theorem~\ref{thm:psi}'s setting. In this section trace risk means the worst expected squared Euclidean error multiplied by $n$.
\begin{theorem}\label{thm:matrix}
Exact unbiasedness is possible precisely when $JW=C$ for some $K\times q$ decoder. When feasible, the simultaneous minimum of $n\operatorname{Cov}_0$ in positive semidefinite order is
\[
 M=C^\top G^\dagger C,\qquad W_*=P^{-1}J^\top G^\dagger C,
\]
where the dagger denotes the Moore--Penrose inverse. The signed average with this decoder has scaled covariance $M-C^\top uu^\top C$. For zero-sum columns and a fixed occupancy covering every nonzero row, the minimum alphabet for unbiasedness alone is $r+1$.
\end{theorem}
\begin{proof}
Apply Appendix~\ref{app:projection} to each output and every linear combination, obtaining $JW=C$ and a matrix lower bound $W^\top PW$ at zero. The image of $G$ is that of $J$ since their left null spaces agree. Hence $JW_*=C$. For any other feasible $W_*+N$, the cross term vanishes by $JN=0$ and the excess equals $N^\top PN$. Direct expectation proves the covariance formula, which attains all directional worst variances at zero.

The image of $J$ must include $d$ as well as $C$. They add one dimension because $d$ sums to one. In orthonormal coordinates in the row span the positive-mass scores $c_i/d_i$ fit in a cube $[-A,A]^r$. Enclose it in the simplex $x_j\ge-A,\ \sum x_j\le rA$ and sample its vertices by barycentric probabilities. Lift the vertices isometrically back to task space. Rank zero uses a single zero label. For general linear targets the same convex containment argument gives one plus the affine dimension of positive-row scores.
\end{proof}

A family of future comparisons requires a decoder for a basis of its span. Indeed, any set of solutions can be stacked and their columns recombined. Supporting every policy difference thus needs one plus the affine dimension of the occupancy hull, subject to coverage. With a strictly positive feasible occupancy the $H S$ state-time balances are independent by backward elimination. Every null direction allows a small perturbation, so the dimension is $HS(A-1)$ for $S$ states and $A$ actions. Recompute on the feasible face if some cells are unreachable.

\begin{proposition}
For a future scalar query $c$, the least worst absolute bias at fixed channel equals
\[
 \min_w\norm{c-Jw}_1=\max_{\norm v_\infty\le1,\ J^\top v=0}c^\top v .
\]
\end{proposition}
\begin{proof}
Linearize absolute residuals by positive and negative slacks. Linear programming duality gives the box from the two slacks and orthogonality from unrestricted weights. The two means $\pm v$ yield identical pair laws, forcing at least the displayed bias at one of them. A linear decoder attains its residual norm by choosing coordinate signs.
\end{proof}

\begin{corollary}[Cost of a missing dimension]\label{cor:missing}
Let $C$ have zero-sum columns and rank $r>0$. If $K\le r$, the worst scaled trace risk of any estimator, biased or unbiased, is at least $n\sigma_r(C)^2/2$, where $\sigma_r$ is the smallest positive singular value.
\end{corollary}
\begin{proof}
Let $U$ have orthonormal columns spanning the image of $C$. The map $b\mapsto J^\top(I-\mathbf1 d^\top)Ub$ takes values in the zero-sum subspace of $\R^K$ since $J\mathbf1=d$. Choose a unit null vector $b$. The range of the coordinates of $Ub$ is at most $\sqrt2$ by Cauchy--Schwarz. Subtracting their $d$-average and dividing by $\sqrt2$ therefore gives a feasible mean $v$. Now $J^\top v=0$ and $\norm{C^\top v}_2\ge\sigma_r(C)/\sqrt2$ since $C^\top\mathbf1=0$. Average squared loss over $\pm v$.
\end{proof}
This obstruction can be weak for nearly redundant comparisons. A small singular value permits a small undetectable contrast in that direction.

For $q$ prespecified outputs with magnitude bounds $L_j$ on the decoded coordinates and residual norms $b_j$, simultaneous intervals centered on the signed averages with half-widths $b_j+L_j\sqrt{2\log(2q/\delta)/n}$ cover with probability at least $1-\delta$ by Hoeffding's inequality and a union bound. The event also protects a subsequently selected member of this list. It does not imply unbiasedness after selection.

\subsection{The cost of precision in the task span}
Absorb predetermined task weights into $C$. Work isometrically in the $r$-dimensional row span. Put
\[T=\tfrac12\sum_i\|c_i\|,\quad B(d)=\sum_i\|c_i\|^2/d_i,\quad B_*=\min_{d\in\D} B(d).\]
Use zero for zero numerators and infinity for uncovered nonzero rows. Assume $v_0\in\D$ satisfies $\|c_i\|\le L v_{0i}$ with a fixed $L\ge2$. For $q$ unscaled pairs their average midpoint works with $L=2q$ by the triangle inequality. The envelope is explicit because rank alone does not control duplication of tasks. Let $d_*$ attain the minimum by compactness and lower semicontinuity. All optima agree on relevant cells by strict convexity there. Let $s_i=c_i/d_{*i}$ with the zero convention and $W_{\max}=\max_i\|s_i\|$.

\begin{lemma}\label{lem:vmom}
For $d_\eta=(1-\eta)d_*+\eta v_0$, $0\le\eta<1$, $z_i=c_i/d_{\eta i}$,
\[4T^2\le B_*\le 2LT,\quad B(d_\eta)\le B_* /(1-\eta),\quad
\mathbb E_{d_\eta}\|z\|^3\le LB_* /(1-\eta)^2.\]
For positive $\eta$, $\max_i\|z_i\|\le L/\eta$.

\end{lemma}
\begin{proof}
Cauchy gives the lower bound with equality when mass is proportional to row norm for a nonzero workload. Substitution of $v_0$ gives the upper bound. The right derivative toward $v$ is $B_*-\sum_i v_i\|s_i\|^2\ge0$, with equality on any other optimum. Thus $\sum_i\|c_i\|\|s_i\|^2\le L\sum_i v_{0i}\|s_i\|^2\le LB_*$. The denominators in the second and third moments dominate $(1-\eta)d_*$ and its square, respectively. The cap follows from $d_\eta\ge\eta v_0$. Equality in the third-moment chain at zero requires saturation of the envelope on nonzero scores and a vanishing directional derivative. For $C=0$ the optimal risks vanish.

\end{proof}
For sampled cell $I$ and a random vector label value $A$ the unbiased trace coefficient is
\[\mathbb E\|A\|^2=B(d)+\mathbb E\|A-c_I/d_I\|^2.\]
This is orthogonality of conditional residuals. Equality to $B_*$ requires an optimal design and exact scores almost surely. By Theorem~\ref{thm:matrix} this reduction loses nothing for nonlinear unbiased estimators.

\begin{theorem}[Fixed effective rank]\label{thm:vector}
Fix integers $q\ge r\ge1$ and envelope $L\ge2$. Take the supremum of the smallest alphabet achieving scaled worst unbiased trace at most $(1+\eps)B_*$ over finite policy-pair workloads of rank at most $r$ satisfying this envelope, $T\ge\tau$, $W_{\max}\le U$. Use $0<\eps\le1/64$, $0<\tau\le1/8$, $U\ge2$. Allow growing state and action sets. Then
\[K_{\rm free}=\Theta_{r,L}(\eps^{-r/2}\log(1/\tau)),\qquad
K_{\rm fix}=\Theta_{r,L}(\eps^{-r/2}\log(1/\tau)+\log\log(eU)).\]
Both lower examples below can be made rank exactly $r$. The frozen design is any exact trace optimum. The adjustable upper design has TV distance at most $\eps/8$ from it. Here $\Theta_{r,L}$ allows constants depending on rank and envelope. For tasks of lower rank use their isometric embedding into $\R^r$.

\end{theorem}
\begin{proof}
Choose $\eta=0$ for frozen collection and $\eta=\eps/8$ otherwise. Set $t=\min(T,1)$, $M=64rL/\eps$. A Cartesian lattice of spacing $h$ on the cube covering a ball of radius $R$, extended to the nearest outside grid lines, takes at most $(3+2R/h)^r$ vertices. Independent stochastic rounding to enclosing endpoints has exactly the required vector mean and total loss at most $rh^2/4$, also on a boundary. Use separate grids for shells and take their union. Coincident labels may be merged.

\par For radii at most $t$ take $h=t\sqrt{\eps/r}$. Integrated loss is at most $\eps B_*/16$.
\par From $t$ to 1 use shells $[a,\min(2a,1)]$ by doubling, with $h=a\sqrt{\eps/(4r)}$. Loss is at most $\eps B(d_\eta)/16$ in total.
\par From 1 to $M$ use the same doubling with $h=a^{3/2}\sqrt{\eps/(4rL)}$. Integrated loss is at most $\eps\mathbb E\|z\|^3/(16L)$.
\par Above $M$, start $a=M$ and set $b=\eps a^2/(32rL)$. Cover up to $b$ using zero and the $2r$ axial vertices $\pm\sqrt r b e_j$. For $a\le u=\|z\|\le b$, assign mass $|z_j|/(\sqrt r b)$ to the appropriately signed vertex. Their sum is at most $u/b$. The remaining mass goes to zero. The second moment is at most $rbu\le\eps u^3/(32L)$. Repeat with $a=b$. No such shell is needed for the adjustable design because $L/\eta<M$.

Thus total excess divided by $\eps B_*$ is bounded by
\[\frac{\eta}{\eps(1-\eta)}+\frac1{16}+\frac1{16(1-\eta)}
+\frac{3}{32(1-\eta)^2}<1.\]
The first two regions cost $O_r(\eps^{-r/2}(1+\log(1/t)))$. The third costs at most a constant depending on $r,L$ times $\sum_{0\le j\le\log_2 M}(1+(\eps 2^j)^{-r/2})=O_{r,L}(\eps^{-r/2})$. In the tail $\eps a/(32rL)$ starts at two and squares. Hence only $O(1+\log\log(eU))$ shells are needed. This proves both upper bounds.

\par\emph{Precision lower bound.}

Use a one-step exogenous context with two signed actions. For each dyadic scale $a=\tau 2^j\le 1/2$ take points in the box $[a/\sqrt r,1.1a/\sqrt r]^r$ on a coordinate grid starting at the lower corner with step $6a\sqrt\eps$. If the grid degenerates, retain its single point. There are at least $(1/(60\sqrt{r\eps}))^r$ points per box, by floor plus one. For each point $g_j$ create a context with probability $p_j$ proportional to $\|g_j\|^{-2}$. Extend the vectors by zeros to $q$ coordinates. The first $r$ pairs choose the positive action with probabilities $(1\pm g_{jk})/2$, the other pairs coincide. Rows of $C$ are $\pm p_jg_j$. Then $T\ge\tau$, the balanced logger is optimal by minimizing reciprocal masses on the two actions, $B_*=4\sum p_j\|g_j\|^2$, and $W_{\max}\le1.1$. The balanced logger supplies envelope 2.

For any design and unbiased vector code let $D_j$ denote the action sign. Then $\mathbb E[D_j A\mid j]=2g_j$. Expanding gives
\[\mathbb E\|A\|^2-B_*=\sum_jp_j\mathbb E[\|D_jA-2g_j\|^2\mid j].\]
Use balls centered at $2g_j$ of radius $4\sqrt\eps\|g_j\|$. Within a grid the distance is at least $12a\sqrt\eps$ and the sum of radii at most $8.8a\sqrt\eps$. Across adjacent scales the smaller ball reaches at most $2.75a$ in norm while the next begins at $3a$. Thus they are disjoint. A ball missing both signs of all levels costs at least $4\eps$ times its equal share of $B_*$. At least three quarters of the balls are hit. Each level hits at most two via its signs. The number of scales is of order $\log(1/\tau)$, proving the bound.

For exact rank if a grid degenerates, add $r$ independent vectors in the same box using a small positive diagonal perturbation of its lower corner. Give the added contexts altogether at most one quarter of total risk share by downweighting their inverse-square weights before normalization. The original balls still have equal shares among themselves and at least two thirds must be hit. No packing condition is needed for the added points.

\par\emph{Range lower bound.}

Use an initial observed block with probability $1/2$. Within this block let both targets of task one choose branch $j=0,\ldots,b$ with probabilities $\alpha_0=1/2$, $\alpha_j=1/(2b)$ otherwise. Given choice $j$, reach its distinct branch with probability $q_j$, else enter a sink. Here $q_0=1$ and $q_{j+1}=q_j^2/(4096b)^2$. Targets choose opposite actions at reached branches only. In this block all other pairs agree. Divide the other half of initial mass equally among $r-1$ blocks with just the corresponding pair taking opposite second-step actions after deterministic reach. When $r=1$ use an inactive second block. Pad extra tasks with zero. Use the active pair's midpoint separately in each observed block, giving envelope 2 because the other contrasts vanish there. Then $T\ge1/8$, $B_*\le4$, and rank is exactly $r$.

In the first block a conditional branch law $h$ yields minimum conditional risk $2\sum_j\alpha_j^2q_j/h_j$ by equal second-step splits. Cauchy gives $h_j=\alpha_j\sqrt{q_j}/S$, $S=\sum_j\alpha_j\sqrt{q_j}$ and conditional risk $2S^2$. Hence absolute first-coordinate scores $R_j=2S/\sqrt{q_j}$ are forced at every optimum. Positive-cell first moment is $\alpha_jq_j/4$ including block mass. With no first coordinate in $[R_j/2,512b/q_j]$, the low levels can supply at most half of it. Higher levels cost at least $(512b/q_j)\alpha_jq_j/8\ge32$, impossible. Apply also to negatives. Intervals are disjoint because $R_{j+1}/2=4096bS/q_j$. Thus at least $2(b+1)$ levels are required. The maximum is at most $2(4096b)^{2^b-1}$, so for large $U$, $b=\lfloor(\log_2\log_2 U)/2\rfloor$ works. Bounded $U$ is covered by the precision lower bound. The maximum of two lower bounds dominates half their sum.

\end{proof}
\paragraph{Precision with biased estimates.}
The packing obstruction also survives sufficiently many samples without exact unbiasedness. Use the unpadded construction with $N$ contexts and $n\ge10^5 N/(\tau^2\eps^3)$. In Lemma~\ref{lem:prior} set $a^2=\eps/4$. Meeting the same trace budget implies a decoder with $\E\norm A^2\le(1+2\eps)B_*$ and $\norm{JW-C}_F\le7\sqrt{B_*/(n\eps)}$. In the distance expansion the error in the cross term is at most $4\sqrt{2N}\norm{JW-C}_F\le\eps B_*$ by Cauchy--Schwarz, $\norm{g_j}\le1$ and $B_*\ge4\tau^2$. The total squared distance is at most $3\eps B_*$. At least one quarter of the balls must still be hit. This proves the precision lower bound in this regime without locating the smallest sufficient sample size.

\paragraph{Worst directions.}
Write $M_d=\sum_i c_i^\top c_i/d_i$. At fixed $d$ rounding adds a positive semidefinite matrix $E$. If the levels stay in the task span and the smallest positive eigenvalue of $M_d$ is $m_0$, then $E\preceq(\operatorname{tr}E/m_0)M_d$ by bounding its largest eigenvalue by its trace. Under mixing, $M_{d_\eta}\preceq M_{d_*}/(1-\eta)$ termwise. Thus at nonzero workload running the construction at tolerance $\eps m_0/(2B_*)$, with $m_0$ evaluated at $d_*$, suffices for relative error $\eps$ in all directions. Without conditioning, adding $\mathrm{diag}(0,.01)$ to $\mathrm{diag}(1,.01)$ doubles the weak variance at less than one percent trace cost. Independent centered jitter on the second coordinate realizes this excess. The two design objectives also differ. Allocate initial mass $h,1-h$ to branches with reaches $1,1/4$. Each of two tasks selects its own branch and contrasts opposite second actions. Balanced splits give diagonal entries $2/h,1/[2(1-h)]$ by the scalar formula. Trace prefers $2/3$, maximum eigenvalue $4/5$. Theorem~\ref{thm:vector} makes no spectral minimax claim.

\section{Algorithms at a specified symbol budget}
\label{sec:alg}

Theorem~\ref{thm:rates} starts from a variance ceiling. A storage system often imposes the opposite constraint, a fixed number $K$ of symbols. We therefore also minimize variance at a given budget. Figure~\ref{fig:algorithm} summarizes the procedure. We use the known distribution of scores for every candidate policy, including the frozen comparator. No observed reward enters the design.

\subsection{One-bit estimation with and without clipping}

We used the two equal target branches of Corollary~\ref{cor:bit} with $q=1/k^2$, $k\in\{1,2,3,4,8,16\}$ and eleven sample sizes from 64 to $10^8$. At the full optimum write $d'=(h/2,(1-h)q/2)$ for total active branch masses and $c'=(1/2,q/2)$ for absolute contrasts. The full coefficient is $(1+\sqrt q)^2/2$. For a symmetric binary code with levels $\pm t$, clip each requested score to this interval and round in expectation. Neutral records get a fair coin. Exact calibration requires $t\ge1+1/\sqrt q$. For a biased competitor minimize
\[
 t^2+n\left[\sum_i(c'_i-td'_i)_+\right]^2
\]
over knots and stationary points between them. We evaluate the actual worst error including the negative squared-mean term by the planar calculation in the appendix. The two coordinates of that calculation are half-differences of the two action means in each branch. The clipped rule optimizes the displayed bound within this family.

\begin{figure}[ht]
\centering\includegraphics[width=.96\linewidth]{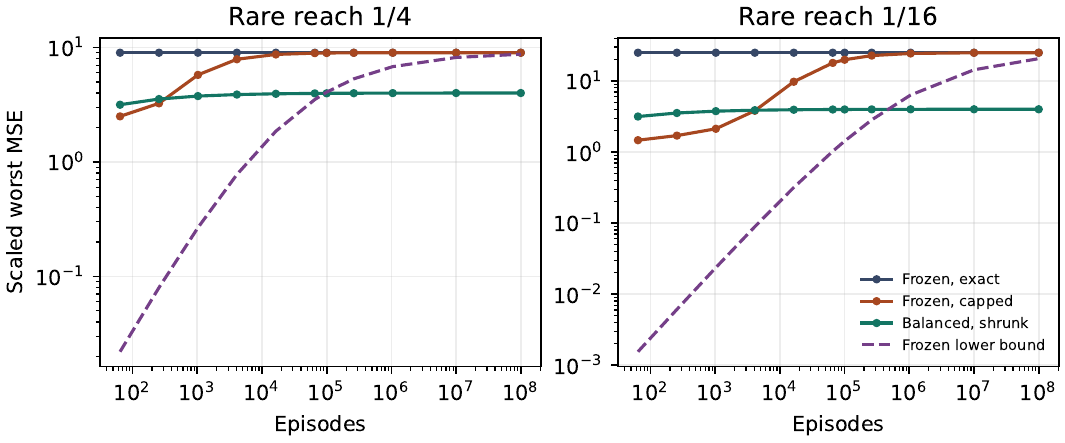}
\caption{One-bit designs. Solid curves use the exact worst scaled risk of each specified rule. The dashed curve bounds every frozen binary channel from below, including procedures using nonlinear count estimators. Lines connect evaluated sizes.}\label{fig:binary}
\end{figure}

At $q=1/4$ clipping wins at $n=256$ (3.250 versus 3.543 for balanced collection with shrinkage). At 4,096 the order reverses (7.890 versus 3.878). At 100,000 the frozen lower bound alone is 4.071 versus 3.975 achieved under redesign. Rarer branches postpone the crossover (Figure~\ref{fig:binary}). At $q=1/256$ clipping still costs only 1.464 at 100,000. The lower bound certifies a separation, without locating the first sample size at which it occurs.

For a nonlinear comparison we projected the signed estimate onto the attainable interval $[-\norm{c'}_1,\norm{c'}_1]$. Projection cannot increase squared error. We sampled 4,000 binomial counts per design at $k=2,4,8$, $n=256,4096,100000$ and half-differences $(0,0),(.4,-.6),(1,1),(0,1),(-1,1)$. The same counts drive linear, shrunk and projected estimates. At the boundary $(1,1)$ for $k=8,n=256$, projection lowered the clipped rule's scaled loss from $1.028\pm.046$ to $.638\pm.041$ while shrinkage raised it to $1.280\pm.054$ (marginal 95\% Student half-widths). These pointwise comparisons do not estimate the minimax risk.

\subsection{Optimal compression of a given logger}

Let $v_1<\cdots<v_m$ be the distinct score values of positive-mass cells, with masses $p_1,\ldots,p_m$ (locally $m$ denotes the number of distinct values). For endpoints $i<j$ define
\[
 C(i,j)=\sum_{i<l<j}p_l(v_l-v_i)(v_j-v_l).
\]
There is an optimal grid drawn from the support. The extreme levels may be moved inward to the extreme scores without increasing loss. Between consecutive support points the loss is affine in a moving interior level while its neighbors stay fixed. Move to a boundary without increasing it. Colliding levels can be merged, and spare levels can be placed at support points. This proves the claim, including ties. The weighted version of the stochastic quantization recursion of \citet{zip,asq} is
\[
 D_1(1)=0,\qquad D_k(j)=\min_{i<j}\{D_{k-1}(i)+C(i,j)\},
\]
with other one-level states infinite. The final coefficient is $B(d)+D_K(m)$ for $2\le K<m$, and $B(d)$ for $K\ge m$. The zero-contrast case is trivial. Backtracking recovers the grid. Our transparent implementation costs $O(Km^2)$ time and $O(m^2+Km)$ space after sorting. The implementation accumulates the interval slope as the right endpoint advances. Specifically, $C(i,j+1)-C(i,j)=(v_{j+1}-v_j)\sum_{i<l\le j}p_l(v_l-v_i)$. This uses only nonnegative increments. For faster optimization of stochastic rounding levels see \citet{asq}.

\subsection{Refining behavior}

For fixed sorted levels $w_1<\cdots<w_K$ spanning both signs, the minimum coefficient over behavior laws is a linear program in $d\in\D$ and cell costs $t_i$. Minimize $\sum_i t_i$ subject to
\begin{align}
 w_1d_i\le\Delta_i\le w_Kd_i,\qquad
 t_i\ge (w_j+w_{j+1})\Delta_i-w_jw_{j+1}d_i
 \quad(1\le j<K).\label{eq:secant}
\end{align}
Indeed, the piecewise linear interpolation of the sampled parabola equals the maximum of its adjacent secants on the covered interval. Multiplying by $d_i$ gives the constraints, also valid on zero rows. The program has two variables per cell and $O(K)$ constraints per cell in addition to flow. A different LP, detailed in Appendix~\ref{app:solver}, brackets the full-record optimum.

\begin{figure}[t]
\centering
\begin{minipage}{.94\linewidth}
\hrule\smallskip
\textbf{Algorithm 1. Budgeted behavior and tag selection}\\
\textit{Input.} Known transitions, two target policies and $K\ge2$.
\begin{enumerate}
\setlength{\itemsep}{1pt}
\item Propagate the target occupancies. Return zero if they coincide. Compute a numerical full-record optimizer and the target midpoint.
\item For midpoint mixture fractions $0,.01,.05,.2,.5,1$, run the weighted recursion. Keep the lowest risk. Also compare the overlap design in Appendix~\ref{app:chord}.
\item For at most three rounds solve Equation~\eqref{eq:secant}, recover an executable occupancy, mix in $0.001$ of the previous occupancy for numerical stability and recompute the levels. Stop on no improvement and retain the best feasible result.
\item Execute the resulting policy. At the sampled cell, draw the adjacent score label by interpolation. Once all rewards arrive, average the products of decoded scores and signs.
\end{enumerate}
\hrule
\end{minipage}
\caption{Steps 1--3 use the known design only. Alternating the two conditional optimizations is a heuristic. Theorem~\ref{thm:rates} uses the explicit grid in its proof.}
\label{fig:algorithm}
\end{figure}

\section{Experimental validation}
\label{sec:exp}

We first verify the constructions with rational arithmetic. We then compare fixed budgets and fixed tolerances on 130 instances, simulate delayed rewards, and test the effect of transition error on 40 additional policy pairs. Sections~\ref{sec:data}--\ref{sec:mail} study shared labels, robustness and storage on historical and simulated data. Appendix~\ref{app:protocol} specifies the generation process.

\subsection{Exact families}

For $b=1,\ldots,7$, the two-step construction has rational reach probabilities with rational square roots. An exact implementation of the weighted recursion with direct interval sums gives the minima in Corollary~\ref{cor:exact}. At $\eps=1/64$, the frozen logger requires $5,7,9,11,13,15,17$ levels, respectively. Mixing in the target midpoint with probability $1/512$ requires five in every case. The largest ratio to $\opt$ for the optimized five-level grid under this mixture is below 1.0068. At the tighter tolerance $\eps=1/1024$, the prescribed mixture requires seven symbols in six cases and five in one.

The last example has $\log_{10}W$ near 375. The examples test the construction at scales where sampling would almost certainly miss the rarest branches. In twelve one-step examples varying contrast and precision, the fixed-logger minimum ranged from 8 to 75. All respected the lower bound for free designs.

\ifdefined\alreadyshown\else
\begin{figure}[t]
\centering
\includegraphics[width=.98\linewidth]{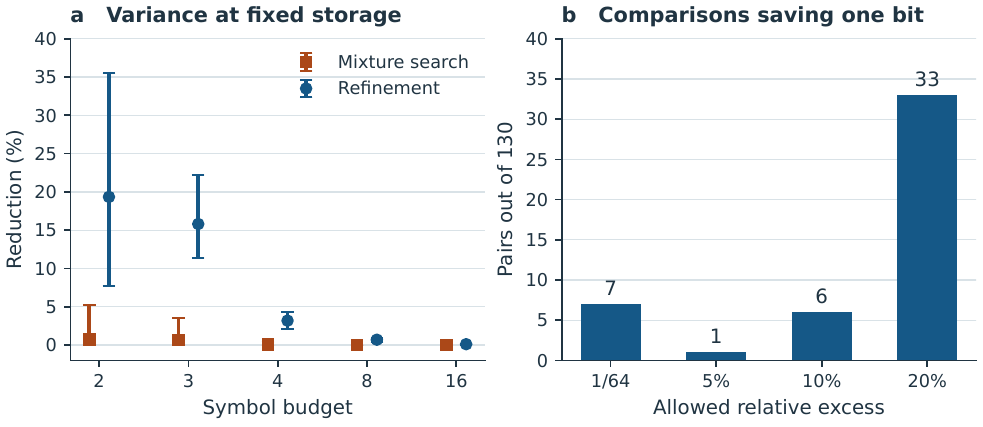}
\caption{Two measures of redesign across 130 policy pairs. Left, median reduction in worst-case variance relative to optimal compression of the frozen numerical logger. Bars span the middle 50\% of paired reductions. Right, number of pairs where refinement saves one fixed-width bit at a given tolerance above the full-record optimum. No pair saved more than one bit.}
\label{fig:tradeoff}
\end{figure}
\fi

\subsection{Matched budgets on stochastic and benchmark kernels}

We generated 90 finite processes and 40 policy pairs on four transition kernels from Gymnasium \citep{gym}. We used FrozenLake at two map sizes, with and without stochastic motion on the smaller map, and CliffWalking. The horizon was six on these kernels. We replaced built-in rewards by delayed outcomes and treated termination as absorption. We evaluate a fixed pair of policies on each kernel and seed. The criterion maximizes over reward means, so this part requires no reward simulation.

The tangent linear program brackets the full-record optimum on all 130 instances with a maximum relative gap below $2\times10^{-5}$. Both constructive grids achieve coefficients below 1.00067 times the numerical lower bound on every instance. The choice of solver matters for this comparison. With the conditional-gradient bound, 20 instances remain inconclusive at tolerance $1/64$ for the adjustable grid. These comparisons use floating-point arithmetic.

\begin{table}[t]
\centering\small
\caption{Mean within-instance risk ratio to optimal compression of the frozen numerical logger. Lower is better. The overlap comparator uses at most three symbols, so it leaves budget unused in the last three rows. The refined procedure includes it as a candidate.}
\label{tab:budgets}
\begin{tabular}{rrrrrrr}\toprule
$K$ & Uniform & Midpoint & $1/512$ mix & Mix search & Overlap & Refined\\\midrule
2 & 7.4504 & 1.5154 & 0.9982 & 0.9628 & 0.7811 & 0.7811 \\
3 & 2.2302 & 1.2147 & 0.9990 & 0.9769 & 0.8863 & 0.8314 \\
4 & 1.8444 & 1.2556 & 0.9997 & 0.9960 & 1.1617 & 0.9635 \\
8 & 1.4879 & 1.2167 & 1.0000 & 0.9996 & 1.3563 & 0.9938 \\
16 & 1.4336 & 1.2094 & 1.0000 & 1.0000 & 1.3865 & 0.9990 \\
 
\bottomrule\end{tabular}
\end{table}

Figure~\ref{fig:tradeoff} reports paired medians, while Table~\ref{tab:budgets} reports mean risk ratios. The distinction matters at two symbols, where the median reduction is 19.35\% and the mean is 21.89\%. The first four alternatives each use optimal compression for their chosen behavior. Uniform selects actions uniformly at each state and time. Midpoint mixes the two target occupancies equally. The $1/512$ mixture is the proof's behavior at $\eps=1/64$, evaluated here with fixed budgets. It changed average performance very little. Searching six fractions helped mostly at small budgets. With two symbols the overlap construction already attained the best achievable coefficient. At four symbols the median paired reduction was 3.19\% for the full procedure and 0.06\% for mixture search alone. At sixteen the full procedure achieved a median reduction of 0.11\%. Both mixture search and refinement include the frozen candidate, so improvements over it are nonnegative by design. Their size is the quantity of interest. For a fixed variance target these ratios also describe relative required sample counts up to integer rounding.

\paragraph{When does a smaller coefficient save a bit?}
For each pair we found the smallest fixed width $\lceil\log_2 K\rceil$ among the tested budgets meeting each variance ceiling. We repeated the classification with both ends of the full-record numerical bracket. No decision changed. At $\eps=1/64$, 32 frozen designs and 39 refined designs qualified with three bits. All others needed four among the tested candidates. Thus seven pairs saved a bit. At 5\%, 10\% and 20\% excess, the corresponding savings occurred in one, six and 33 pairs. The counts need not increase with tolerance because both methods can cross the same boundary. These are achieved widths for the tested procedures. The global minimum over policies is unknown in this suite.

\begin{table}[t]
\centering\small
\caption{Four-symbol refinement. Mean and SD summarize percentage reductions relative to the frozen numerical logger. Intervals are marginal 95\% Student intervals across seeds within each family. Median milliseconds cover the full-record solve and the subsequent batch of all five budgets and controls.}
\label{tab:families}
\begin{tabular}{lrrrrrrr}\toprule
Family & $n$ & Mean & SD & Low & High & Solve & Batch\\\midrule
cliff & 10 & 5.06 & 4.99 & 1.49 & 8.63 & 475 & 414 \\
dense & 30 & 2.86 & 0.73 & 2.59 & 3.13 & 203 & 195 \\
dry4 & 10 & 4.23 & 2.85 & 2.19 & 6.26 & 367 & 270 \\
ice4 & 10 & 8.87 & 6.62 & 4.14 & 13.61 & 416 & 284 \\
ice8 & 10 & 3.10 & 1.09 & 2.32 & 3.88 & 862 & 625 \\
small & 30 & 1.64 & 1.68 & 1.01 & 2.27 & 80 & 71 \\
sparse & 30 & 4.21 & 1.18 & 3.77 & 4.65 & 544 & 372 \\
 
\bottomrule\end{tabular}
\end{table}

Table~\ref{tab:families} shows substantial variation by policy pair. The largest average four-symbol reduction occurred on the slippery four-by-four map. These intervals describe the specified generators. The same seeds recur across families, and the benchmark maps are fixed. The table does not support inference to an arbitrary deployment population.

\subsection{Finite episodes, delay and misspecification}

We simulated four two-branch environments, three reward patterns and four estimators with 256 replicates each. The selected estimator minimizes the three-symbol coefficient over the six mixture fractions, without LP refinement. Every estimator used 4,096 independent records per replicate. We reused random numbers across methods. The frozen, midpoint and selected methods each used three symbols. The full baseline retained all distinct cell scores.

\begin{table}[t]
\centering\small
\caption{Dense rewards with second-branch reach probability $1/256$. The target is approximately 0.27627. Low and high bound a marginal 95\% interval for the replicate mean. Cutoff counts late outcomes as zero. The selected mixture coincided with the midpoint.}
\label{tab:samples}
\begin{tabular}{lrrrrrr}\toprule
Method & Mean & SD & Low & High & RMSE & Cutoff\\\midrule
frozen & 0.27467 & 0.04771 & 0.26880 & 0.28054 & 0.04764 & 0.13740 \\
midpoint & 0.27570 & 0.01431 & 0.27393 & 0.27746 & 0.01429 & 0.13719 \\
selected & 0.27570 & 0.01431 & 0.27393 & 0.27746 & 0.01429 & 0.13719 \\
full & 0.27539 & 0.00995 & 0.27416 & 0.27661 & 0.00997 & 0.13784 \\
 
\bottomrule\end{tabular}
\end{table}

\begin{figure}[ht]
\centering
\includegraphics[width=.98\linewidth]{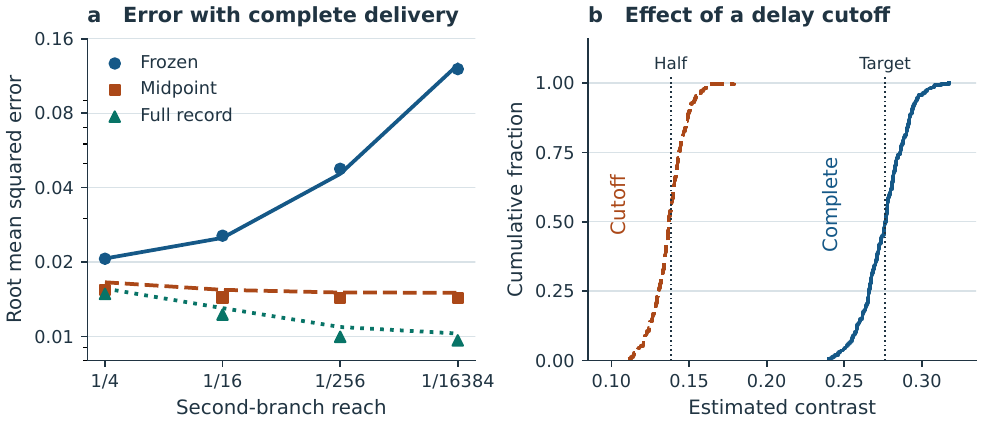}
\caption{Dense rewards, 4,096 episodes per estimate. Left, analytic root mean squared errors (lines) and estimates from 256 replicates (markers) on a logarithmic vertical scale. Frozen and midpoint use three symbols. Right, empirical cumulative distributions for the midpoint at reach $1/256$. Dotted lines mark the expected estimates with and without dropping late negative signs.}
\label{fig:delivery}
\end{figure}

Figure~\ref{fig:delivery} shows that the three-symbol frozen estimator becomes less precise as the second branch becomes harder to reach. The full-record estimator improves over the same range. In Table~\ref{tab:samples} the midpoint lowered RMSE from 0.04764 to 0.01429. Full records gave 0.00997. We delayed all negative signs longer than all positive signs. Reordering preserved every complete estimate, as required by the pooled model. An early cutoff halved the expected contrast because it kept only positive signs and the scores have mean zero. Thus signal-dependent censoring is consequential even though signal-dependent latency alone is harmless.

Under sparse rewards at the same reach probability, the target was only 0.000879. The selected estimator had RMSE 0.01480, over an order of magnitude larger than the signal. A lower worst-case variance need not make a comparison useful at the available sample size.

The mismatch experiment distinguished two cases. At nominal reach $1/4$, doubling only the logging reach moved the selected estimate's expectation by $0.08125$ under dense rewards. Independently corrupting 5\% of tags to the first label at the nominal reach produced bias $-0.03719$. In contrast, using an estimated common branch probability for both logger and target design caused no population bias when both executed under the same true kernel in this particular family. The ratio cancels the shared reach factor. This exception does not extend to an arbitrary misspecified MDP.

More precise estimates of the kernel need not improve the frozen pipeline. At true reach $1/256$, increasing the pilot from 32 to 8,192 trials increased the mean three-symbol risk coefficient from 4.39 to 8.54 across 100 seeds. With a small pilot the half-count adjustment can substantially overestimate rare reach. This shifts allocation towards the rare branch and happens to reduce the cost of quantization. It is not a general argument for using small pilots.

\subsection{Structured targets and a reversal under transition error}
\label{sec:drift}

To test whether the findings extend to policies that pursue a goal, we used the dry and slippery four-by-four FrozenLake maps with $H=8$ and four symbols. For each map, backward induction gives the optimal probability $Q$ of reaching the goal by the horizon after each state-action choice. Divide each action row by its maximum, using zero for an all-zero row. Each policy mixes 20\% uniform exploration with a softmax policy. We multiply the normalized values by 6 for the first policy and 1 for the second and add independent Gaussian noise of standard deviation 0.35 before applying the softmax. Both targets act uniformly after termination. Seeds 5100--5119 generate 20 pairs per map. Mean goal probabilities were 0.409 and 0.022 on dry terrain, but only 0.011 and 0.005 on ice. Goal probabilities characterize the targets. The delayed outcome still has arbitrary cell means.

\begin{table}[ht]
\centering\small
\caption{Structured targets. $B_K$ is the median nominal coefficient. Gain is the median paired percentage reduction from frozen to one start, then from one to seven starts. Brackets give marginal median intervals. Last columns show median worst absolute bias at three contamination rates.}
\label{tab:drift}
\begin{tabular}{llrrrrrr}\toprule
Map & Starts & $B_K$ & Gain & Interval & 1\% & 5\% & 10\%\\\midrule
Dry & One & 0.669 & 15.35 & [13.98, 16.13] & 0.0112 & 0.0544 & 0.1050 \\
Dry & Seven & 0.664 & 0.00 & [0.00, 0.00] & 0.0114 & 0.0553 & 0.1068 \\
Slippery & One & 0.183 & 6.97 & [6.17, 8.36] & 0.0011 & 0.0056 & 0.0111 \\
Slippery & Seven & 0.177 & 5.08 & [2.98, 6.01] & 0.0011 & 0.0055 & 0.0109 \\
 
\bottomrule\end{tabular}
\end{table}

Algorithm~1 refines only the best initial candidate. A stronger control refines all six mixtures and the overlap code separately, then keeps the best result. The seven-start search reduced risk by a further 5.08\% at the median on ice. On dry terrain the median incremental reduction rounded to zero (Table~\ref{tab:drift}). Across the two maps the median tangent solve took 619--665 ms per policy pair, the initial pool about 25 ms and one refinement 38--60 ms. Six additional refinements cost another 294--339 ms. In a separate run, median peak allocations traced by Python for the four stages were 2.37, 1.90, 1.87 and 1.94 MiB, respectively. Tracing excludes some native allocations. Times measure elapsed time on a shared machine. For the gain intervals we use order statistics 6 and 15 of 20 independent paired gains per map. Binomial tails give coverage at least $1-2\Pr\{\mathrm{Bin}(20,1/2)\le5\}>0.95$ for a population median under that generator, including ties. The comparisons are descriptive and share seeds across maps.

For a contamination fraction $\gamma$, replace each transition row $P_t(\cdot\mid s,a)$ by $(1-\gamma)P_t(\cdot\mid s,a)+\gamma\overline P_t(\cdot\mid s)$, where the bar denotes the uniform average over actions. Keep the nominal Markov logger and tag channel fixed. On unvisited rows use uniform choices. Recompute the logger's joint mass $J'$ and both target occupancies in the changed process, giving contrast $\Delta'$. The worst absolute bias is exactly $\norm{J'w-\Delta'}_1$ by choosing each reward mean to match the residual sign. This is a population calculation.

\begin{figure}[ht]
\centering
\includegraphics[width=.94\linewidth]{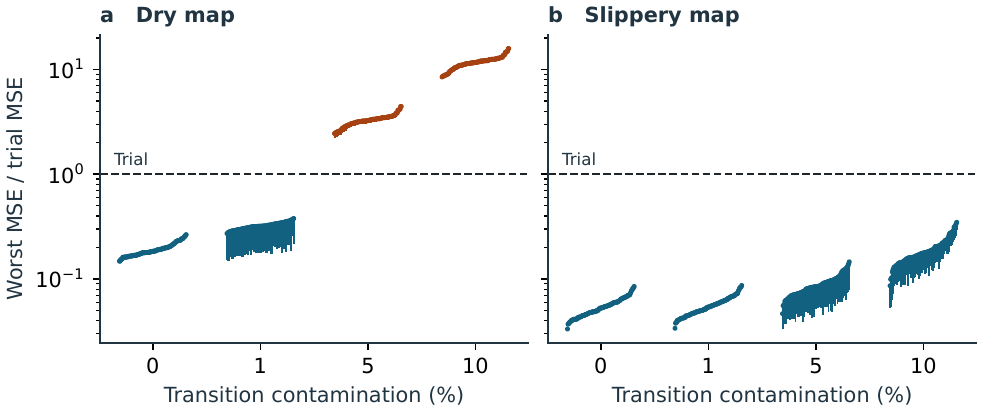}
\caption{Population error bounds relative to the randomized trial at 4,096 episodes. Each group contains 120 vertical intervals (20 pairs by six procedures), sorted independently by upper endpoint. Dots mark upper bounds. The dashed line marks equal risk. The vertical scale is logarithmic. These are deterministic bounds, not sampling intervals.}
\label{fig:drift}
\end{figure}

A simple alternative randomizes the entire episode equally between the two targets and records the assignment as a tag scored $+2$ or $-2$. This implementation remains unbiased in any shared kernel, with worst mean squared error $4/n$. It retains the private assignment until tagging. Reconstructing the assignment from a nominal cell posterior would lose this protection. With correct transitions every tested nominal coefficient was below 1.07. Yet for $n=4096$ and $\gamma=0.05$ on dry terrain, even squared worst bias exceeded $4/n$ for every pair and all six nominal implementations (frozen, midpoint, overlap, best initial candidate and both refinements). The reverse comparison also admits a certificate. Write $C$ for worst absolute bias, $V$ for the second moment of the decoded score under drift and $R$ for worst mean squared error. Then
\[
 \max(C^2,V/n)\le R\le C^2+V/n .
\]
The two lower bounds use a bias-maximizing reward and the all-zero mean vector respectively. The upper bound drops the squared expectation from the variance. At $n=4096$, these inequalities settle every comparison with the two-arm trial. The trial wins on dry terrain at 5\% and 10\% contamination. All six nominal procedures win at the remaining settings, including 10\% on ice (Figure~\ref{fig:drift}). \ifdefined\extendedversion At 1\% contamination on dry terrain, all nominal designs still win at 16,384 episodes, but all lose by 65,536. Appendix~\ref{app:risk} derives an $O(m\log m)$ algorithm to locate such reversals across sample sizes.\fi\ Different target pairs and maps induce different contrasts. This comparison does not isolate a causal effect of slipperiness.

\section{How many comparisons can one tag support?}\label{sec:data}

We distinguish three questions. Can a shared tag reproduce a prescribed matrix of scores? How much does a short code increase estimation error when the truth is known? How much encoding noise would real logged clicks incur? Only the controlled experiment answers the second question.

\subsection{Rank and precision in a controlled experiment}

Use $q=2,4,8$ equiprobable actions and 16 contexts with strength $g=i/16$, $1\le i\le16$, of probability proportional to $g^{-2}$. Compare each of $q$ policies with uniform. Policy $j$ chooses action $j$ with probability $g\beta_j$ and otherwise samples uniformly, with $\beta_j$ equally spaced from $.25$ to 1. The vector score on action $a$ is $gR_a$, where $R_{aj}=(q\Ind\{a=j\}-1)\beta_j$. The rank is $q-1$ since positive diagonal scaling preserves the rank of the centering matrix.

At the minimum alphabet $q$, emit row $R_a$ with probability $g$ and otherwise emit a uniformly chosen row. Since the rows sum to zero, this is calibrated. For larger alphabets round the radius to adjacent multiples of $1/L$ and retain the row index only for positive radii. This uses at most $1+qL$ symbols. With $L=16$ the zero level is unused. Because action and context are independent, every radial scheme scales the full null covariance by the ratio of rounded to original radial second moments. At minimum alphabet the displayed scheme gives ratio $1/\E g^2$. No optimality in variance is assumed for these particular grids.

\begin{table}[t]
\centering\small
\caption{Shared tags under fair sign noise. Trace and maximum eigenvalue are exact scaled risks. Simulation gives the mean scaled squared error at $n=4096$ and a marginal 95\% Student half-width across 500 replicates. The ratio is to full logging at the same uniform action law.}\label{tab:multi}
\begin{tabular}{rrrrrrrr}\toprule
Targets&Rank&Labels&Trace&Maximum&Simulation&Half-width&Ratio\\\midrule
2 & 1 & 2 & 1.063 & 1.063 & 1.049 & 0.127 & 25.350 \\
2 & 1 & 5 & 0.080 & 0.080 & 0.080 & 0.011 & 1.898 \\
2 & 1 & 9 & 0.054 & 0.054 & 0.053 & 0.006 & 1.299 \\
2 & 1 & 32 & 0.042 & 0.042 & 0.039 & 0.005 & 1.000 \\
4 & 3 & 4 & 5.625 & 3.383 & 5.474 & 0.470 & 25.350 \\
4 & 3 & 9 & 0.421 & 0.253 & 0.416 & 0.038 & 1.898 \\
4 & 3 & 17 & 0.288 & 0.173 & 0.291 & 0.025 & 1.299 \\
4 & 3 & 64 & 0.222 & 0.133 & 0.223 & 0.019 & 1.000 \\
8 & 7 & 8 & 25.250 & 7.540 & 25.216 & 1.414 & 25.350 \\
8 & 7 & 17 & 1.890 & 0.565 & 1.948 & 0.109 & 1.898 \\
8 & 7 & 33 & 1.294 & 0.386 & 1.300 & 0.070 & 1.299 \\
8 & 7 & 128 & 0.996 & 0.297 & 1.011 & 0.058 & 1.000 \\
 
\bottomrule\end{tabular}
\end{table}

Table~\ref{tab:multi} separates feasibility from precision. The simplex rule at minimum alphabet multiplies trace by 25.35. Two positive radial levels reduce that factor to 1.90. These score sets occupy a union of rays, so their small alphabets do not test worst-case filling of an $r$-dimensional region in Theorem~\ref{thm:vector}.

We also used means $.8\cos(a+i'/5)$ and $-.99+.08\Ind\{a=i'\bmod q\}$ with zero-based action and context indices $a,i'$. For each combination of $q$, reward law, encoding (simplex or $L=1,2,4,8,16$) and $n=256,4096,65536$, we sampled 500 independent multinomial histograms of the label-sign pairs. We compared scaled squared vector error and squared error along a fixed leading eigenvector of the true covariance with the corresponding predictions from
\begin{equation}
 n\operatorname{Cov}(\widehat\theta)=\sum_z p_z w_z w_z^\top-\theta\theta^\top .
 \label{eq:matrixrisk}
\end{equation}
Median absolute relative discrepancies across the 162 settings were 2.73\% for trace and 4.04\% for the leading direction. Choosing the direction before simulation avoids maximizing over noisy sample covariances.

\subsection{One million held-out impressions with observed rewards}

We used the complete random-policy \emph{all} campaign in the Open Bandit Dataset \citep{study13,obd}. All 1,374,327 rows carried marginal propensity $1/80$, with 80 distinct items and 4,768 clicks. We used November 24--25, 2019 (370,608 rows) for design and November 26--30 (1,003,719 rows, 3,540 clicks) for evaluation. All rewards in this comparison were recorded clicks.

Rank items by design-period click rate, breaking ties by item index, and partition the ranking into four equal tiers. The four most frequent values of \texttt{user\_feature\_1} in that period receive strengths $1,.8,.6,.4$ in frequency order. Other values receive $.2$. Each target draws uniformly from its favored tier with probability $g$ and otherwise uniformly from all items. The comparator samples all items uniformly. Thus the four scores have the preceding form with $\beta_j=1$. At each position we use the marginal item propensity. These are item-level contrasts averaged over the logged position distribution. A joint slate intervention could change the response to each item.

For item group $a$ and tier $j$ write $w=g(4\Ind\{a=j\}-1)$. Full-log inverse propensity scoring (IPS) averages $wO$ for click $O$. Self-normalized IPS divides $\sum(1+w)O$ by $\sum(1+w)$ and subtracts the overall click mean. The doubly robust (DR) baseline averages $w(O-\widehat m_a)+g(\widehat m_j-\overline m)$, where $\widehat m_a$ is the design-period click mean by position, strength category and tier, smoothed with 50 pseudo-observations at the global training mean. Missing groups use that mean and $\overline m$ averages the four predictions. All three baselines can use joined records. The compressed method stores only the radial tag and uses uncentered clicks. We compare equal spacing with knots minimizing training-frequency-weighted radial interpolation loss among subsets of the five strengths, including zero and one as endpoints.

\begin{table}[t]
\centering\small
\caption{Observed click comparisons in basis points. The daily range uses the five held-out daily IPS estimates. Last four columns give conditional standard deviations due solely to random encoding, for equal spacing (E) or fitted grids (F) with the indicated label counts.}\label{tab:click}
\begin{tabular}{rrrrrrrrrr}\toprule
Tier&IPS&SNIPS&DR&Daily min&Daily max&E9&F9&F13&F17\\\midrule
1 & 14.93 & 15.16 & 15.15 & 12.23 & 16.24 & 0.191 & 0.144 & 0.072 & 0.029 \\
2 & 3.58 & 3.58 & 3.52 & -0.84 & 6.06 & 0.171 & 0.125 & 0.062 & 0.015 \\
3 & -7.91 & -7.90 & -7.96 & -12.59 & -2.44 & 0.160 & 0.103 & 0.049 & 0.014 \\
4 & -10.60 & -10.72 & -10.71 & -13.17 & -6.79 & 0.155 & 0.099 & 0.048 & 0.017 \\
 
\bottomrule\end{tabular}
\end{table}

The full-log estimates agree in sign on the five-day aggregate (Table~\ref{tab:click}). For the top tier, fitting the nine-label grid reduced conditional encoding SD from .191 to .144 basis points. Thirteen labels use the same four fixed bits and reduce it to .072. We computed these SDs by summing $O^2(4\Ind\{a=j\}-1)^2(g-l)(h-g)$ across records for bracketing knots $l,h$, then taking the square root and dividing by sample count. We also simulated 256 independent rounds of encoding for each marginal estimator. For the first tier the fitted thirteen-label grid produced a mean encoding error of $.0039$ basis points with a marginal 95\% Student half-width of $.0094$. Nonclicks have zero contribution, so generating their random choices is unnecessary for this calculation. The deployed grid requires no click information. The full score has 20 distinct vectors. Daily variability exceeds encoding noise, and the second tier changes sign across days. Repeated exposures and possible slate interactions preclude interpreting the encoding SD as a population uncertainty interval. There is no independent ground truth for these constructed targets.

\subsection{Using the full bit budget}

Four bits leave three unused labels after allocating three radii to each of four tiers and one common zero. We allocate these slots by minimizing training interpolation loss separately for each ray and each possible number of positive knots. We then enumerate the four counts subject to the label budget. The squared length of every ray vector is 12, so weighting observations by training clicks minimizes empirical trace under this restriction. Weighting all impressions equally avoids using outcomes to place knots. Both rules use the same previously defined tiers. Conditional calibration holds for either choice because rounding preserves each score.

\begin{table}[ht]
\centering\small
\caption{Total conditional encoding variance across four click contrasts, in squared basis points on the held-out period. Shared uses identical knots. The other rules spend the full allowance on tier-specific knots.}\label{tab:slots}
\begin{tabular}{rrrrrr}\toprule
Bits&Shared labels&Shared&Allocated labels&Impressions&Clicks\\\midrule
3 & 5 & 0.35991 & 8 & 0.11349 & 0.11616 \\
4 & 13 & 0.01372 & 16 & 0.00338 & 0.00314 \\
 
\bottomrule\end{tabular}
\end{table}

At four bits, impression weighting reduced this component by about 75\% (Table~\ref{tab:slots}). The reduction held on each of the five evaluation days. Training clicks gave a further small gain at four bits and a loss at three. The comparison holds the realized log fixed. None of these changes affects full-record sampling error or demonstrates a gain in policy value.

\section{Choosing a code under transition error}\label{sec:pilot}

A fixed episode mixture lets us change what is recorded without changing the trajectories. Use the same four levels $\pm2,\pm2/3$ for a nominal cell score and the transition-free prefix score. Toss a private coin choosing the latter with probability $\lambda$. Let $d$ be the true mixture occupancy, $w_i$ the nominal conditional score (zero on unsupported rows), $a_i= d_i w_i$, and $\Delta'$ the true contrast. Put $a_\lambda=(1-\lambda)a+\lambda\Delta'$. If the two decoder second moments are $V_0,V_1$, the scaled worst MSE is
\begin{equation}
 (1-\lambda)V_0+\lambda V_1+
 \max_{\norm r_\infty\le1}\{n[(a_\lambda-\Delta')^\top r]^2-(a_\lambda^\top r)^2\}.
 \label{eq:mix}
\end{equation}
This follows by total expectation and the variance identity. Appendix~\ref{app:risk} computes the maximum by a two-dimensional sweep. For each fixed $r$ the quadratic coefficient in $\lambda$ is $(n-1)((a-\Delta')^\top r)^2\ge0$. Taking maxima over rewards and models preserves convexity.

For a fixed policy and common initial law, perturbing each transition row by total variation at most $\delta$ changes its normalized occupancy in one-norm by at most $D=\min(2,(H-1)\delta)$. Indeed a stochastic kernel contracts one-norm, and each replacement adds at most $2\delta$. Summing the resulting bounds $2t\delta$ over uniform time gives the claim, including for policies on histories by applying the recursion to prefixes. Thus the contrast changes by at most $2D$. For fixed nominal conditional scores bounded by $L$ everywhere, worst bias is at most $(L+2)D$ by the triangle inequality. If conditional second moments are at most $Q$, their expectation changes by at most $QD/2$ by total variation. The prefix endpoint instead stays calibrated at every common kernel.

\subsection{Calibration by observed actuator replacements}

The controller issues commands. With unknown probability $\gamma$ an actuator substitutes a uniformly drawn action, even if it equals the command. An independent pilot provides $M$ indicators of replacement. This is extra instrumentation. We retain the commanded action for the policy likelihood. Candidate rates are $0,.01,.05,.10$. Consider 41 codes, one for each nominal rate and $\lambda=0,.1,\ldots,.9$, plus pure prefix. All codes see the same collection law and retain two bits. A mixture indicator is never transmitted.

\begin{enumerate}
\item For every candidate kernel propagate both policies. Compute the cell component of Equation~\eqref{eq:mix} for every code. Estimate $V_1/4$ by averaging conditional four-level costs over eight times within each of 8,192 independent paths, then across paths.
\item Plug-in uses the maximum binomial likelihood rate and its cell score. The confidence-set rule keeps rates for which both inclusive binomial tails at the observed count are at least .025. Restore all rates if none survive. Minimize the largest normalized risk over that set after adding $\sqrt{\log(4/.01)/(2\cdot8192)}$ to each estimated $V_1/4$, capped at one.
\item As a stronger average-risk control, minimize the posterior mean of the estimated normalized risks with a uniform prior on the four rates. The oracle minimizes the evaluation objective over all 41 codes knowing the true environment.
\end{enumerate}

At a listed true rate, the confidence-set rule's minimized upper value bounds the chosen conditional worst MSE times $n/4$ with probability at least .94. Each excluded tail has probability at most .025 by binomial summation. A path contributes a number in $[0,1]$. Hoeffding's inequality and a union bound over the four training models give simultaneous upper bounds with probability at least .99. The coefficient of each normalized prefix moment is $\lambda\ge0$, so no further union over plans is needed. The bound is per policy pair. It neither ranks procedures nor applies off the candidate grid.

\subsection{A controlled change of operating regime}

We used 40 new seeds (6100--6139) on each of the four maps in Appendix~\ref{app:protocol} and two six-state, three-action processes. One draws independent transition rows from a symmetric Dirichlet with concentration .25 per coordinate. The other moves left, stays, or moves right with clipping at the two ends. Both start in state 2 (zero-based) and use independent unit-parameter Dirichlet policy rows. The small FrozenLake maps use the goal policies of Section~\ref{sec:drift}. The other benchmark maps use Dirichlet policies. All horizons are eight. We tested the listed rates and three unlisted rates $.025,.075,.15$. We integrated the pilot counts exactly using binomial probabilities. Holdout prefix moments used 16,384 independent paths per setting. The oracle benefits from optimizing on those holdout moments.

\begin{table}[t]
\centering\small
\caption{Worst MSE times $4096/4$, averaged over calibration counts, maps, seeds and listed (Grid) or unlisted (Other) rates. CS denotes confidence-set selection and Post the uniform-prior rule. Difference is CS minus plug-in, with paired 95\% Student half-width. Wins count lower-risk seed averages for CS out of 40.}\label{tab:pilot}
\begin{tabular}{lrrrrrrrr}\toprule
Rates&$M$&Plug-in&CS&Post&Oracle&Difference&Half-width&Wins\\\midrule
Grid & 32 & 0.4735 & 0.4132 & 0.3766 & 0.3139 & -0.0603 & 0.0062 & 40 \\
Other & 32 & 0.6905 & 0.4768 & 0.4639 & 0.3853 & -0.2137 & 0.0122 & 40 \\
Grid & 128 & 0.3686 & 0.3604 & 0.3430 & 0.3139 & -0.0082 & 0.0016 & 40 \\
Other & 128 & 0.5516 & 0.5018 & 0.5114 & 0.3853 & -0.0499 & 0.0049 & 40 \\
Grid & 512 & 0.3184 & 0.3188 & 0.3165 & 0.3139 & 0.0004 & 0.0001 & 0 \\
Other & 512 & 0.5465 & 0.4764 & 0.5298 & 0.3853 & -0.0701 & 0.0083 & 40 \\
Grid & 2048 & 0.3139 & 0.3172 & 0.3139 & 0.3139 & 0.0033 & 0.0001 & 0 \\
Other & 2048 & 0.5447 & 0.4585 & 0.5369 & 0.3853 & -0.0862 & 0.0105 & 40 \\
 
\bottomrule\end{tabular}
\end{table}
\begin{figure}[t]
\centering\includegraphics[width=.98\linewidth]{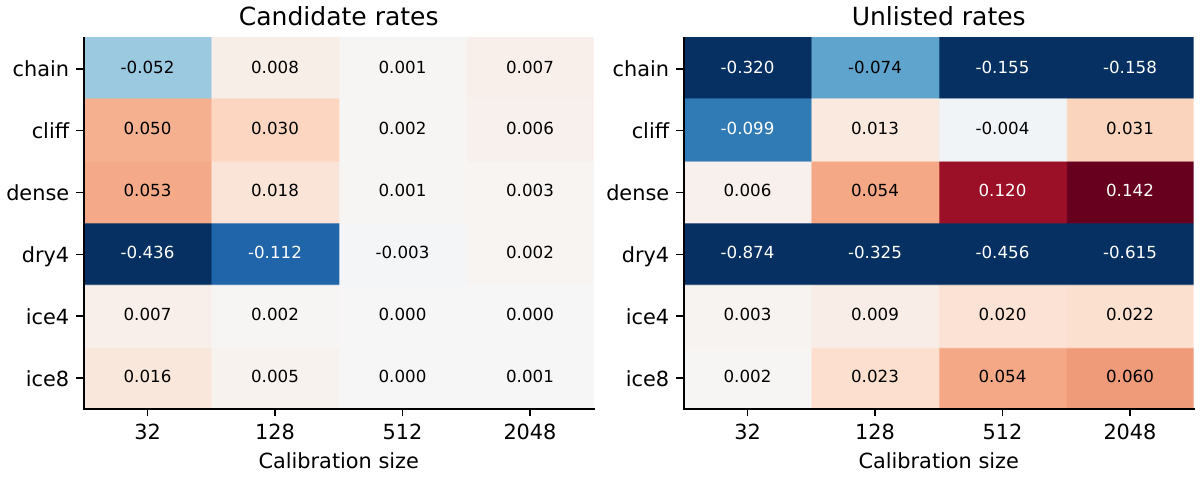}
\caption{Normalized risk differences between confidence-set selection and plug-in by environment and pilot size. Negative values favor confidence-set selection. Colors saturate at absolute difference .14.}\label{fig:pilot}
\end{figure}

We took the maximum over reward means for each selected plan before averaging over the pilot. This permits an adversary to change means with the pilot. We averaged across the fixed maps and rates within each seed before computing paired intervals. The same seeds recur across environments. At listed rates the conservative rule helped at 32 and 128 trials and lost at 512 and 2,048 (Table~\ref{tab:pilot}). In each listed comparison all 40 paired signs agreed, giving two-sided sign-test $p<10^{-10}$ even after Bonferroni correction for four pilot sizes under independent seed draws. This describes the specified generators. The posterior control achieved lower average risk than the confidence-set rule at every listed pilot size, consistent with the equal weighting of the four rates.

The dry map drives the early advantage (Figure~\ref{fig:pilot}). At 32 trials, deleting it changed the listed difference from $-.0603$ to $+.0148$ with half-width $.0076$. Deleting any one of the other five environments preserved the negative sign. With better calibration, the likelihood estimate usually locates the true grid point, while the confidence set can still contain several rates. At unlisted rates the plug-in procedure can concentrate on a wrong model. Restoring the entire set after an empty inversion can then favor the prefix fallback. The off-grid gains are empirical and depend on that convention.

\subsection{Protecting against the largest regret}\label{sec:regret}

A difficult environment may dominate worst risk even if all plans perform equally there. To measure avoidable loss, let $L_{ij}$ be conditional worst MSE times $n/4$ under rate $i$ and plan $j$, and $A_{ij}=L_{ij}-\min_h L_{ih}$. Let $F_{ki}$ be the binomial mass at pilot count $k$ under rate $i$. Draw one plan for the whole experiment using row $k$ of a stochastic matrix $R$. All plans share the same decoding levels. As in Table~\ref{tab:pilot}, worst reward means are chosen conditional on the selected plan.

\begin{proposition}[Pilot decision]\label{prop:pilot}
With a finite rate set and plan library, the smallest maximum expected regret equals
\[
 \min_R\max_i\sum_{k,j} F_{ki} R_{kj} A_{ij}
 =\max_{\pi\in\mathcal P}\sum_k\min_j\sum_i\pi_i F_{ki} A_{ij},
\]
where $\mathcal P$ is the probability simplex on the rates. If every estimated loss is within $\delta$ of its true value, a rule within $\xi$ of the estimated optimum has maximum regret at most $4\delta+\xi$ above the true optimum.
\end{proposition}
\begin{proof}
Maximization over rates is equivalent to maximization over their mixtures. Finite minimax interchanges this maximization with minimization over stochastic matrices. For each count put all mass on a minimizing plan, which yields the dual expression. Each row minimum changes by at most $\delta$, hence every regret by at most $2\delta$. Apply this bound to the fitted and true optimal rules.
\end{proof}

For the four rates, only the normalized prefix moment requires simulation. Since its coefficient lies in $[0,1]$, two-sided Hoeffding bounds give $\delta=\sqrt{\log(8/\alpha)/(2\cdot8192)}$ with probability at least $1-\alpha$ per task. The numerical gap $\xi$ is separate. We solved the training linear program after removing dominated plans and counts with maximum probability at most $10^{-10}$. We used pure prefix for removed counts. Reevaluating the primal rule and dual prior over all counts and plans gave a maximum gap below $1.2\cdot10^{-8}$ across 960 problems. This checks optimization of simulated losses only.

\begin{table}[ht]
\centering\small
\caption{Maximum over rates of pilot-averaged regret relative to the holdout oracle, then averaged over maps and seeds. Guard minimizes maximum training regret. Wide uses an expanded prior. Other rates are absent from both training grids.}\label{tab:guard}
\begin{tabular}{lrrrrrr}\toprule
Rates&$M$&Plug-in&CS&Post&Guard&Wide\\\midrule
Grid & 32 & 0.2724 & 0.1272 & 0.1034 & 0.0805 & 0.1120 \\
Grid & 128 & 0.1027 & 0.0779 & 0.0560 & 0.0420 & 0.0747 \\
Grid & 512 & 0.0103 & 0.0103 & 0.0051 & 0.0046 & 0.0185 \\
Grid & 2048 & 0.0000 & 0.0061 & 0.0000 & 0.0000 & 0.0024 \\
Other & 32 & 0.5801 & 0.1968 & 0.1718 & 0.1637 & 0.0507 \\
Other & 128 & 0.3669 & 0.2645 & 0.3414 & 0.3375 & 0.0245 \\
Other & 512 & 0.3595 & 0.1919 & 0.3595 & 0.3702 & 0.0160 \\
Other & 2048 & 0.3593 & 0.1562 & 0.3593 & 0.4417 & 0.0076 \\
 
\bottomrule\end{tabular}
\end{table}

At $M=32$, Guard reduced maximum listed regret by 22\% relative to Post (paired difference $-.0229\pm.0020$ across 40 seed averages, marginal 95\% Student interval). All six map averages and all 40 seed averages favored Guard on this criterion. Its mean regret increased from .0627 to .0781. At $M=2048$ both had negligible regret on the grid, but Guard incurred .4417 on unlisted rates (Table~\ref{tab:guard}). The dual prior protects against alternatives included in the decision problem. With enough pilot data a wrong grid can select a code with persistent bias.

As a retrospective sensitivity analysis, Wide kept the same 41 plans and added rates $.02,.04,.06,.08,.12,.14,.16,.18,.20$ to the uniform prior. This costs nine more training simulations of 8,192 paths per task. Maximum unlisted regret at 2,048 fell to .0076 (Wide minus Post $-.3516\pm.0199$), at a cost of .0024 on listed rates. The wider grid brackets all test rates. This experiment diagnoses sensitivity to model coverage and gives no guarantee under arbitrary drift.

\section{How many bytes does a policy comparison need?}
\label{sec:mail}

\paragraph{A randomized campaign with delayed outcomes.}
The MineThatData experiment assigned 64,000 customers with equal probabilities to one of two email campaigns or no email. It recorded visits and purchases over the following two weeks \citep{hillstrom,maildata}. We ask what an analyst could recover if the recency and assignment fields were replaced by a single tag while outcomes matured. The file contains 9,394 visitors and 578 purchasers. The outcomes and assignments are historical. The retention rule and target policies are our experimental choices.

\paragraph{One tag for a fixed comparison.}
For a customer whose last purchase was $j$ months ago, $j=1,\ldots,12$, consider sending an email with probability $g_j=(13-j)/12$, choosing either creative equally often. Compare this policy with sending nothing. This one-step example has no transition model to fit. Under the historical assignment, dividing each action probability difference by $1/3$ gives scores $3g_j/2$ for either email and $-3g_j$ for no email. These 24 distinct scores capture all the information needed for the full-score average. Retaining them losslessly already merges the two creatives. A tag designed this way cannot generally evaluate a later comparison between the creatives.

\paragraph{What compression changes.}
We optimize the grid using the empirical recency distribution and the documented assignment law, without consulting outcomes. For a binary event $O$, estimate the difference in event probabilities by averaging $w_Z(O-c)$. The choices $c=1/2$ and $c=0$ give the signed estimator divided by two and ordinary inverse propensity weighting, respectively. Both are unbiased under random assignment because the expected score within each recency group is zero. Only the centered choice inherits our minimax variance calculation. Conditional on the original records, independent rounding adds zero mean error and variance
\[
 \frac{1}{n^2}\sum_{\ell=1}^n (O_\ell-c)^2
 \big(s_\ell-u_\ell\big)\big(v_\ell-s_\ell\big),
\]
where $s_\ell$ is the historical score and $u_\ell,v_\ell$ bracket it on the grid. Exact levels contribute zero. This conditional calculation requires no assumptions about a population model for the observed outcomes.

\begin{figure}[ht]
\centering
\includegraphics[width=.98\linewidth]{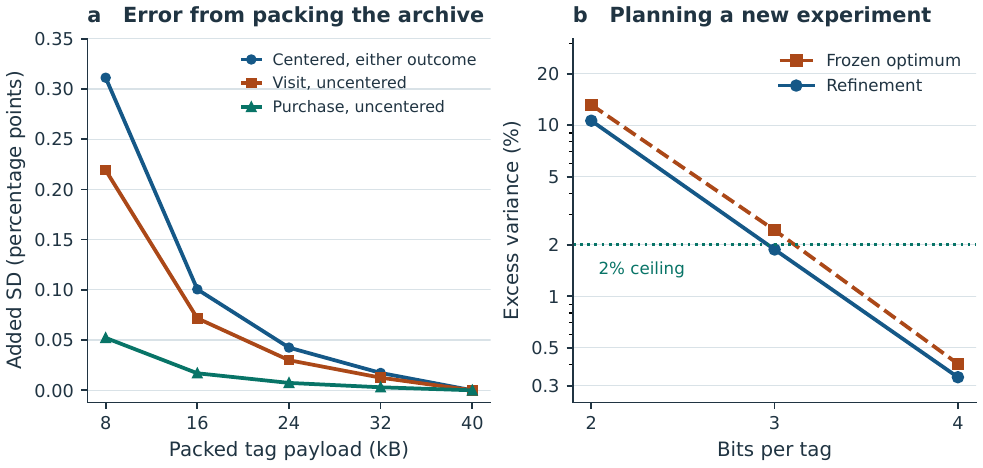}
\caption{A two-week email comparison. Left, standard deviation of the encoding error conditional on 64,000 records. The centered curves coincide because $(O-1/2)^2=1/4$. The horizontal axis counts packed tags only (1 kB is 1,000 bytes). Right, prospective excess over optimal full-record variance under the empirical recency mix, on a logarithmic scale. At three bits the two designs straddle the illustrative 2\% threshold.}
\label{fig:mail}
\end{figure}

At eight labels, the centered estimator adds 0.0425 percentage points of standard deviation for either endpoint (Figure~\ref{fig:mail}). An equally spaced grid adds 0.0494. With the same optimized grid, the uncentered eight-label estimator adds 0.0300 points for visits and 0.0074 for purchases because a zero outcome contributes no rounding error. Its full-score estimates are 3.710 and 0.299 percentage points, respectively. Replaying the packed eight-label stream with 256 independent encoder seeds gives empirical error standard deviations of 0.0312 and 0.0071 points. These repetitions measure encoding variability on the same records. They do not measure uncertainty about the campaign's population effect.

\begin{table}[ht]
\centering\small
\caption{Historical assignment. Payload and lookup are bytes for 64,000 packed labels and one dense lookup table, respectively. Encode and decode are median milliseconds per batch. The last two columns divide the worst-case variance of the centered estimator by its lossless historical counterpart. Equal uses equidistant levels spanning the same scores.}
\label{tab:mail}
\begin{tabular}{rrrrrrr}\toprule
$K$ & Payload & Lookup & Encode & Decode & Optimized & Equal\\\midrule
2 & 8,000 & 592 & 1.84 & 0.14 & 2.2268 & 2.2268 \\
4 & 16,000 & 1,184 & 2.82 & 0.18 & 1.1281 & 1.1733 \\
8 & 24,000 & 2,368 & 3.56 & 0.21 & 1.0230 & 1.0308 \\
16 & 32,000 & 4,736 & 4.76 & 0.25 & 1.0038 & 1.0071 \\
24 & 40,000 & 7,104 & 6.48 & 0.28 & 1.0000 & 1.0029 \\
 
\bottomrule\end{tabular}
\end{table}

\paragraph{What the byte count includes.}
Packing three bits per record instead of five reduces the tag payload from 40,000 to 24,000 bytes, a 40\% reduction at 2.30\% higher worst-case variance under the original assignment (Table~\ref{tab:mail}). One byte per label uses 64,000 bytes in either case. With a separate eight-byte matching key per record, the same payload saving would be only 16,000 out of 552,000 bytes, or 2.90\%, before outcomes and other overhead. This example assumes the matching service removes the key before analysis. The decoder never uses it. The storage gain applies while labels await outcomes. Once joined, the analyst needs only counts by label and outcome.

The lookup column charges eight bytes per entry of a $36\times K$ channel and per decoding weight. It is a reusable implementation cost and excludes temporary arrays. An exact label can also be computed directly by arithmetic. We measured 32 random record permutations per budget. Encoding covers sampling from precomputed cumulative probabilities using supplied uniforms and packing the labels. Decoding covers unpacking. These timings exclude design, lookup construction, random number generation, matching, input/output and network transport. Actual savings depend on record layout and the lifetime of pending labels.

\paragraph{Storage at equal precision.}
The 40\% figure holds the number of records fixed. Consider instead a new cohort under the original assignment law and the same context distribution. Let $R_K$ denote the optimized variance ratio in Table~\ref{tab:mail}. To match the worst variance of 64,000 lossless observations, collect $n_K=\lceil 64{,}000 R_K\rceil$ observations. For $h$ additional bits per pending record and width $k=\lceil\log_2 K\rceil$, the cohort requires
\[
  M_K(h)=\left\lceil n_K(k+h)/8\right\rceil\ \text{bytes}.
\]
This calculation assumes a single packed batch, all records pending together and no constraint on recruitment. It excludes reusable tables. It measures a hypothetical repeat experiment, since the archive cannot supply extra observations.

\begin{table}[ht]
\centering\small
\caption{Modeled pending bytes at matched precision. Columns give extra bits per record, including any external key. The 24-level lossless code uses five bits. More observations can cost more than the bits saved per observation.}
\label{tab:capacity}
\begin{tabular}{rrrrrr}\toprule
Width & Observations & $h=0$ & $h=8$ & $h=64$ & $h=96$\\\midrule
1 & 142,516 & 17,815 & 160,331 & 1,157,943 & 1,728,007 \\
2 & 72,200 & 18,050 & 90,250 & 595,650 & 884,450 \\
3 & 65,470 & 24,552 & 90,022 & 548,312 & 810,192 \\
4 & 64,244 & 32,122 & 96,366 & 546,074 & 803,050 \\
5 & 64,000 & 40,000 & 104,000 & 552,000 & 808,000 \\
 
\bottomrule\end{tabular}
\end{table}

At $h=64$, the three-bit design requires 65,470 observations and 548,312 bytes, only 0.67\% less than the lossless reference. At $h=96$ it uses more storage than that reference. The four-bit code uses the fewest bytes among the tested widths in both cases (Table~\ref{tab:capacity}). Each additional observation must carry its own key. This is why the design with the smallest tag can be a poor choice for a storage-constrained experiment.

\paragraph{What redesign could add in a new experiment.}
Let $p_j$ denote the observed recency frequency and $\pi_x,\pi_y$ the two target action laws. Given $j$, the full-record optimum assigns probabilities $(1/4,1/4,1/2)$ to the two campaigns and control. Indeed, Cauchy--Schwarz gives a minimum conditional coefficient $(\sum_a|\pi_x(a|j)-\pi_y(a|j)|)^2=4g_j^2$, attained by allocation proportional to absolute differences. Thus $\opt=4\sum_j p_jg_j^2$. The historical policy costs $9\opt/8$ before compression. A trial assigning customers equally to the two target policies and retaining only that assignment has coefficient 4.

With eight labels, optimal compression of the frozen optimum costs $1.02433\opt$. Refining all seven starts from Section~\ref{sec:drift} yields $1.01877\opt$. At a variance ceiling of $1.02\opt$, three bits therefore suffice with redesign and the frozen logger needs four. Its sixteen-label coefficient is $1.00403\opt$. This illustrative threshold lies between the observed coefficients. Both tested codes miss the stricter $1/64$ target at eight labels. These calculations concern a future randomized study with the same recency distribution. They establish a feasible improvement without assuming that historical outcomes were collected under the new policy.

\subsection{Which reporting systems could use this design?}
\label{sec:applications}

\paragraph{Experiment analysis.}
Full-log off-policy evaluation supports inverse propensity weighting and doubly robust estimators \citep{wang}. If analysts can retain outcomes linked to full covariates, they can fit outcome models or revisit policy choices. Our setting trades that flexibility for a small pending record devoted to one contrast. Before deployment, an experimenter would need to verify the randomization probabilities, join completeness, attainable packed size and the business cost of changing assignments. A reduction in variance per observation does not price the emails sent, or justify changing a contact policy by itself.

\paragraph{Delayed conversion reporting.}
In display advertising a conversion may occur well after the impression \citep{chapelle}. A controlled experiment could attach a tag at exposure and close the binary endpoint only after a common attribution window. This requires recording nonconversions too. Commercial reporting interfaces may violate this assumption. For example, AdAttributionKit can delay postbacks and limit source-identifier detail according to the reporting tier \citep{apple}. Delay alone leaves complete counts unchanged. Losing label detail can destroy identification.

For an outcome-independent reporting channel $Q$ mapping intended tags to delivered tags, replace $J$ in Equation~\eqref{eq:projection} by $JQ$. An unbiased comparison survives precisely when $\Delta$ is in the column space of $JQ$. If every tag collapses to one, this space contains only multiples of $d$, which cannot include a nonzero contrast of sum zero. This gives a check for systems with known coarsening and complete delivery. Applying it to an actual platform would require validating the reporting law, including dependence on the outcome and on other users.

\subsection{Serialization, lookup and reconstruction}\label{sec:system}
We measured a pending-record pipeline on resampled campaign cells using 21 random batches at each of three sizes. Each record has an eight-byte unique key. We randomized method order within a batch. Raw retains recency and arm as separate bytes. Exact packs the 24 lossless scores into five bits and deflate compresses the same score indices as a byte stream at level six. Packed and aligned use the same eight-level grid in three bits and one byte respectively. We serialized the keys and payload, sorted the keys to build an index, matched independently shuffled arrivals by binary search, reconstructed scores and reduced signed products. The signs here are synthetic to time reconstruction. Every recovered label and join permutation was checked.

\begin{table}[ht]
\centering\small
\caption{Median costs for pending records. Bytes include keys. Peak is traced allocation in MiB. Encode, index including lookup, decode including reduction, and total are milliseconds. Rate is millions of records per second. Marginal medians need not add.}\label{tab:runtime}
\begin{tabular}{rlrrrrrrr}\toprule
Records&Layout&Bytes&Peak&Encode&Index&Decode&Total&Rate\\\midrule
8192 & aligned & 73728 & 0.59 & 0.40 & 0.66 & 0.15 & 1.21 & 6.78 \\
8192 & deflate & 70528 & 0.46 & 0.25 & 0.66 & 0.40 & 1.31 & 6.23 \\
8192 & exact & 70656 & 0.62 & 0.21 & 0.66 & 0.49 & 1.36 & 6.03 \\
8192 & packed & 68608 & 0.64 & 0.55 & 0.66 & 0.27 & 1.48 & 5.53 \\
8192 & raw & 81920 & 0.47 & 0.05 & 0.66 & 0.22 & 0.92 & 8.87 \\
65536 & aligned & 589824 & 4.25 & 2.50 & 9.62 & 0.55 & 12.75 & 5.14 \\
65536 & deflate & 564754 & 3.27 & 2.15 & 9.73 & 1.72 & 13.59 & 4.82 \\
65536 & exact & 565248 & 4.95 & 0.98 & 9.62 & 2.30 & 12.91 & 5.08 \\
65536 & packed & 548864 & 4.80 & 3.18 & 9.75 & 1.24 & 14.17 & 4.63 \\
65536 & raw & 655360 & 3.31 & 0.30 & 9.68 & 0.59 & 10.58 & 6.19 \\
262144 & aligned & 2359296 & 16.81 & 11.99 & 57.51 & 3.18 & 73.59 & 3.56 \\
262144 & deflate & 2259035 & 12.87 & 8.88 & 57.65 & 7.82 & 75.04 & 3.49 \\
262144 & exact & 2260992 & 19.81 & 4.25 & 57.65 & 10.38 & 72.56 & 3.61 \\
262144 & packed & 2195456 & 19.19 & 14.87 & 57.60 & 5.19 & 77.87 & 3.37 \\
262144 & raw & 2621440 & 13.06 & 1.18 & 57.20 & 3.52 & 61.74 & 4.25 \\
 
\bottomrule\end{tabular}
\end{table}

At 65,536 records the packed eight-level stream took 548,864 bytes against 565,248 for the lossless fixed-width score (Table~\ref{tab:runtime}). Its median total time was 14.17 ms (interquartile range 13.90--14.65), including 9.75 ms for the index and join. At 262,144 records it processed 3.37 million records per second versus 4.25 million for raw storage. Smaller packets did not imply lower latency. These measurements include random rounding and Python allocation tracing. They exclude precomputed design, network headers, transport and durable writes. The packet sizes give the serialized communication volume, not measured network latency.

We also transmitted the binary and ternary designs of Corollary~\ref{cor:bit} over a persistent local TCP connection in 31 randomized pairs of 100,000 records. Starting with sampled branch and action categories, we timed rounding, packing, transfer into a preallocated buffer, key matching and signed reduction. One bit instead of two reduced the packet from 825,000 to 812,500 bytes including keys (1.52\%). Median total times were 19.79 and 20.31 ms for one and two bits respectively. For one bit the median encode, transfer, join and decode times were 1.17, .29, 17.70 and .73 ms, with 4.18 MiB peak traced allocation. Local transfer omits remote network contention and the packet counts exclude protocol headers. The smaller payload matters most when the matching service already retains keys.

\subsection{When the label or sign is lost}

Consider balanced binary cells with means $.4,-.4$ and scores $\pm2$. Their product with the sign has mean $.8$ and is positive with probability $.7$. Deliver by a deadline with probabilities $\rho_+,\rho_-$ conditional on the product sign, and independently flip the tag with probability $p$. Missing contributions are zero among $n$ known starts. For a fixed calibration multiplier $f$ the raw first and second moments and corrected risk are
\begin{align*}
 m&=2(1-2p)(.7\rho_+-.3\rho_-),\quad v=4(.7\rho_++ .3\rho_-),\\
 R(f)&=(fm-.8)^2+f^2(v-m^2)/n .
\end{align*}
These follow by conditioning on the product sign. Equal delivery permits correction by $1/[\rho(1-2p)]$ unless $p=1/2$. At that point swapping the cell means preserves the data law under equal delivery. With unknown unequal delivery, a positive outcome probability $1/2$ and both rates $1/2$ gives the same delivered sign masses as probability $3/4$ and rates $1/3,1$. Applying this ambiguity at one cell destroys identification even with a complete label.

We used a unit deadline with unit-rate exponential or lognormal delays (log mean zero and log SD one), giving common rates $1-e^{-1}$ or $.5$. A third law assigned conditional rates $.8,.2$. Each setting used 3,000 independent pilots of $M=32,512,8192$ trials, balanced across product signs for delivery, and a separate $M$ known labels for flip calibration. We added half a success and one trial to each pooled estimate. Flip rates were $.05,.35$ at calibration, then unchanged or raised by $.05$. We integrated the evaluation loss exactly at $n=4096$. We compared the raw rule, inversion with denominator $\max(10^{-5},\widehat\rho(1-2\widehat p))$, a cap replacing the floor by $.25$, and inversion using the true flip probability and equally weighted mean delivery.

Under exponential delay, $.35$ flips and 32 calibration trials without drift, estimated inversion had median risk .096 but mean above $10^7$. Estimates reaching or crossing one half activated the arbitrary numerical floor. Capping reduced mean risk to $.0625\pm.0013$ (marginal 95\% Student half-width), versus .421 raw and .0170 with known rates. The uncapped mean depends strongly on the floor. Under lognormal delay and a flip increase from .05 to .10, the capped risk at 8,192 trials was $.01018\pm.00005$, versus .00290 using current rates. For correlated delivery at .05 flips without drift, even the true average-rate correction cost 1.442 versus .0104 raw. Estimating a marginal delivery probability cannot repair an incorrect independence assumption.

\section{Discussion and limitations}
The largest theoretical gap arises from scores that are both expensive to represent and unlikely to occur. Its operational relevance depends on how accurately their contribution must be preserved. In particular a numerical near-minimizer of full-record risk can have a much smaller range than the exact optimum. The numerical comparisons measure attainable gains at matched budgets. They cannot certify the minimum over collection policies.

The results also depend on when the record disappears. The prefix estimator requires action likelihoods under every candidate policy at the time of collection. Unrecorded confounding of actions and transitions can invalidate cancellation. If full covariates remain available after the reward arrives, outcome modeling and retrospective changes of target become possible. Our rank lower bound concerns a single common decoding table without side information. Across-episode adaptation can reveal additional information. For example, two rounds that swap the meanings of two labels can each admit an unbiased decoder, yet swapping reward means exchanges their round laws and preserves unordered counts. Round-specific calibration does not ensure pooled identification.

Trace control weights the chosen task coordinates. A guarantee for one poorly measured direction may require a different design. Similarly, error from a misspecified model does not disappear with additional outcomes. A fixed calibration residual can outweigh a second-moment advantage, and a conservative encoder can cost precision when the model is already accurate. The simulations hold the uncertainty family fixed. The click and campaign examples quantify encoding variation on specific historical records, without establishing policy values in a new population or a privacy guarantee.

\section{Conclusion}
The information needed for policy evaluation is determined jointly by the sampling policy, the queries and the error criterion. Exact calibration forces representation of every relevant score. At finite sample sizes only some rare branches are statistically resolvable, and their number can determine the optimal alphabet even for nonlinear estimators. Two decisions follow. First compare allocations at the intended sample size, since clipping can remove the advantage of redesign. Then price the whole record. In the two-route example a one-bit saving halves the label payload but saves only 1.52\% with a 64-bit key.

\appendix
\section{Projection onto the observed signed counts}
\label{app:projection}

Write $U_n$ for any estimator with finite worst variance and eliminate independent decoder randomness by conditioning. For a symbol $z$ with mass $p_z>0$ the joint probability of observing $(z,b)$, $b\in\{-1,1\}$, equals
\[
 \frac12\left(p_z+b\sum_iJ_{iz}r_i\right).
\]
Ignore null columns. At $r=0$ define $S_z=\sum_{l=1}^nY_l\Ind\{Z_l=z\}$. By independence and fair signs, these variables have mean zero, squared norm $np_z$ in $L^2$, and zero cross-products in expectation. We can treat a count estimator as a symmetric function of the ordered sample. The log likelihood derivative in coordinate $i$ at zero is $\sum_z J_{iz}S_z/p_z$, which depends only on the counts. The full cube permits each such perturbation. Differentiating the finite sum defining $\E_r U_n$ and using exact unbiasedness gives
\[
 \Delta_i=\sum_z J_{iz}\frac{\E_0[U_nS_z]}{p_z}.
\]
Thus $w_z=\E_0[U_n S_z]/p_z$ satisfies the required moment equations. Orthogonal projection gives
\[
 n\Var_0 U_n\ \ge\ \sum_z p_z w_z^2 .
\]
Conversely, for any feasible $w$ the pooled counts $N_{z,+},N_{z,-}$ give
\[
 \widehat\theta=\frac1n\sum_z w_z(N_{z,+}-N_{z,-}),\qquad
 n\Var_r(\widehat\theta)=\sum_zp_z w_z^2-\theta^2.
\]
The expectation is $\theta$, and $r=0$ attains the largest variance. This proves Equation~\eqref{eq:projection}. If no weights exist, a vector orthogonal to the columns of $J$ changes the contrast but leaves observed probabilities unchanged. Small positive and negative multiples of it give observationally identical models with different answers.

\section{The overlap baseline}
\label{app:chord}

Assume $T>0$ and use the flow polytope in Equation~\eqref{eq:flow}. Additional inequality constraints may exclude the extrapolated endpoints used below. Let $L=\max\{\ell:u,v\in\D,\ u-v=\ell\Delta\}$. Then $1\le L\le 1/T$. At the midpoint of a maximizing pair, assign binary scores $\pm2/L$ with joint masses $u/2,v/2$. This gives risk $4/L^2$. For any two-symbol design, positive and negative scores must both occur since the mean weight is zero. Write them as $b,-a$ with $a,b>0$. Feasibility implies $-ad\le\Delta\le bd$. Thus $d+\Delta/a$ and $d-\Delta/b$ are nonnegative and satisfy the flow equations by $F\Delta=0$. Hence $1/a+1/b\le L$. Mean zero gives a second moment of $ab\ge4/L^2$. This proves binary optimality.

At three symbols, retain the two nonzero scores on joint masses $L\Delta^+/2$ and $L\Delta^-/2$, with the common mass $\min(u,v)$ receiving zero. Here $\Delta^+$ and $\Delta^-$ are the positive and negative magnitudes. Risk equals $4T/L$. For any design with scores $-a,0,b$ the same separation bound holds. Each sign must carry at least $T$ in absolute first moment, so the risk is at least $(a+b)T\ge4T/L$. A code without zero may do better. We use this calculation as a strong baseline. It has no range-complexity conclusion for general $K$.

\section{Numerical bounds and verification}
\label{app:solver}

For a nonnegative candidate score magnitude $a$, the tangent inequality
\[
 \frac{\Delta_i^2}{d_i}\ge2a\abs{\Delta_i}-a^2d_i
\]
follows by completing a square, with zero cost assigned when both numerator and denominator vanish. We minimize the sum of cell epigraph variables subject to these inequalities, nonnegativity and the flow equations. The initial expansion points are $2^j$ for $-4\le j\le4$. We reconstruct a policy from the primal solution by normalizing the nonnegative part, recompute its feasible occupancy by forward propagation and mix in $10^{-7}$ of $d_0$. This gives an upper bound and a new point per cell equal to its absolute score capped at twice the largest current point for that cell.

For a lower bound, take the nonnegative part of the negated inequality marginals returned by the solver. Divide each cell's row by the maximum of one and its row sum. This gives nonnegative weights $\lambda_{il}$ summing to at most one over points $a_{il}$. Let $c_i=\sum_l\lambda_{il}a_{il}^2$. Summing tangent inequalities yields
\[
 \opt\ \ge\
 2\sum_{il}\abs{\Delta_i}\lambda_{il}a_{il}
 -\max_{v\in\D}v^\top c .
\]
The support term is computed by finite-horizon backward induction with reward $c$ and division by $H$. This bound requires no exact dual optimality. Keep the largest lower and smallest upper values, stopping at relative gap $(\mathrm{upper}-\mathrm{lower})/\mathrm{upper}<2\times10^{-5}$ or 24 rounds. The conditional-gradient comparator uses at most 350 steps, each with a Bellman maximization and 32 bisections. The LP refinement and additional mixture comparisons are post hoc analyses.

The tangent LP uses two variables per cell and one inequality per cell per expansion point. Each support check costs $O(HS^2A)$ arithmetic operations for dense dynamics with $S$ states and $A$ actions. The asymptotic alphabet result assumes the mathematical optimum. On finite instances an implemented grid can be checked directly by dividing its feasible risk by the numerical lower bound. We make no exact bit-complexity claim about the floating-point solver.

\begin{table}[ht]
\centering\small
\caption{Weighted recursion including sorting, interval costs and reconstruction of grids with 2, 3, 4, 8 and 16 levels. Medians over five inputs. Peak allocations are traced by Python and may omit native workspaces.}
\label{tab:scale}
\begin{tabular}{rrr}\toprule
Cells & Milliseconds & Peak MiB\\\midrule
64 & 8.1 & 0.15 \\
256 & 22.8 & 1.64 \\
512 & 63.7 & 6.21 \\
1024 & 183.9 & 24.35 \\
2048 & 783.2 & 96.63 \\
 
\bottomrule\end{tabular}
\end{table}

We tested the recurrence against enumeration on 30 seven-cell samples and a direct joint-mass LP with a forced marginal. Independent rational recursion uses exact products of interior distances. We compared full-record lower and upper bounds from separate solvers and checked the pooled estimator against a direct 40,000-episode rollout on slippery FrozenLake. Table~\ref{tab:scale} illustrates the quadratic memory cost. Doubling the number of cells from 1,024 to 2,048 increases the median traced peak from 24.35 to 96.63 MiB.

\section{Replication protocol}
\label{app:protocol}

\paragraph{Exact examples.}
The branch probabilities are as in the proof. Including the time factor, the mass on each signed branch score is $\alpha_jq_j^{3/2}/(4S)$. The rest receives score zero. Under the mixture, use initial probabilities $(1-\eta)h_j+\eta\alpha_j$ and balanced branch actions. For the exogenous family use $\tau=2^{-l}$ with $l=3,6,9,12$ and $\eps=4^{-j}$ with $j=3,4,5$. We use rational arithmetic before converting ratios or logarithms for reporting.

\paragraph{Generated processes.}
For each of the small, dense and sparse families, use seeds 0 through 29. The triples $(H,S,A)$ are $(2,3,2)$, $(5,6,3)$ and $(8,8,3)$. Draw independent unit-parameter Dirichlet transition rows, then the initial distribution and target action rows. In the sparse family retain only the two largest transition probabilities per row and renormalize. Benchmark seeds 0 through 9 generate two Dirichlet policies on each kernel. We read the discrete tables from Gymnasium 0.29.1. The identifiers dry4, ice4 and ice8 denote deterministic four-by-four, slippery four-by-four and slippery eight-by-eight FrozenLake. The cliff kernel is CliffWalking. Every terminal transition enters one additional absorbing state with identical uniform target policies. The comparison still allows structurally unrestricted signed cell means. The allocation comparisons require finite flows and control over collection. Sections~\ref{sec:data} and~\ref{sec:mail} separately use historical logs.

\paragraph{Simulation.}
Both targets choose the initial branch uniformly. The two reach probabilities are $1$ and $q$, with $q\in\{1/4,1/16,1/256,1/16384\}$. Pool common cells and order the remaining cells by branch and action. The reward-mean vectors are zero, $(.25,.7,-.4,.4,-.9)$ and $(0,0,0,.9,0)$. Draw cells, tags and outcomes by inverse transformation with NumPy seeds 2000 through 2255. Draw delay uniformly on the integers from zero to 19 and add 20 for negative outcomes. Sort by arrival and separately test a delay cutoff of 20. The cutoff estimator includes only positives in the numerator but divides by the full count. Its mean is $\sum_i\Delta_i(1+r_i)/2=\theta/2$. Standard deviations use the sample correction and mean intervals use the two-sided Student quantile. Rare outcomes make normal approximations unreliable, so exact coefficients are the primary metric.

\paragraph{Stress tests.}
Multiply the logger's second reach probability by $1/2$, 1 or 2 while holding the estimand fixed. Independently replace the tag by the first label with probability zero or .05. Compute population bias by summing joint probabilities. Separately, for the first three values of $q$, use 100 seeds starting at 9000 and pilot sizes 32, 512 and 8,192. With $X$ observed successes use $\widehat q=(X+1/2)/(n_{\rm pilot}+1)$. Choose the behavior using $\widehat q$ and evaluate the true target under $q$. On each branch the estimated contrast and visit mass contain the same estimated reach probability, which cancels. Executing the designed initial action law in the real process restores the correct moment. The same cancellation need not hold when target and logger reach rates differ.

\paragraph{Artifacts and compute.}
The experiment uses Python 3.11.9, NumPy 2.4.6, SciPy 1.17.1 and the HiGHS backend on an Intel Core i7-10700 CPU with OpenBLAS and OpenMP thread counts set to one. The replay compares scientific fields of the benchmark, simulation and structured-policy runs to absolute plus relative tolerance $10^{-10}$. The generated processes and benchmark maps use synthetic outcomes. Section~\ref{sec:mail} uses the published campaign endpoints. The released aggregate has counts of assignments, visits and purchases by recency and arm. Every purchaser visited, so the three counts recover the joint outcome histogram in each cell. The campaign replay shuffles this histogram, samples tags without access to the outcomes and decodes pooled counts after a bit-packing round trip. Seeds 7100--7355 drive these replays. Seeds 3100--3131 drive the separate timing runs.

\section{When does the randomized trial overtake a fixed design?}
\label{app:risk}

The bounds in Section~\ref{sec:drift} suffice at 4,096 episodes. At other sample sizes the bounds can straddle the trial risk. Here we compute the population optimum over rewards for a given deployed code without enumerating reward vectors. This observation concerns evaluation under specified drift. It does not estimate the drift from observations.

\begin{proposition}
Let $a=J'w$, $c=a-\Delta'$ and $V=\sum_{iz}J'_{iz}w_z^2$. The worst mean squared error of the signed average under the changed process is
\[
 R_n=\frac{V}{n}+\max_{r\in[-1,1]^m}
 \left\{(c^\top r)^2-\frac{(a^\top r)^2}{n}\right\}.
\]
It takes $O(m\log m)$ arithmetic operations to evaluate this expression after forming $a,c,V$. The ratio $nR_n/4$ to the balanced randomized trial is nondecreasing in $n$ and diverges whenever $c\ne0$.
\end{proposition}
\begin{proof}
The formula follows by adding squared bias and variance. Set $x=a^\top r$ and $y=c^\top r$. Central symmetry allows us to maximize on the upper boundary of the attainable $(x,y)$ polygon. Indeed, at any fixed $x$, a maximum of $y^2$ occurs at an endpoint, and the negative of a lower endpoint is an upper endpoint at $-x$.

Rows with $a_i=0$ contribute $\abs{c_i}$ each to the upper boundary. For other rows let $p_i=\abs{a_i}$, $q_i=c_i\operatorname{sign}(a_i)$ and order them by decreasing $q_i/p_i$. Start at $x=-\sum p_i$, $y=\sum_{a_i=0}\abs{c_i}-\sum q_i$. Traverse segments $(2p_i,2q_i)$ in that order. This maximizes $y$ at every $x$ because any horizontal increment assigned to a smaller slope before a larger one is exhausted can be transferred to the latter without loss. Ties are harmless. Evaluate $y^2-x^2/n$ at both ends of each segment and at any interior stationary point of a strictly concave segment quadratic. If all $a_i$ vanish, the boundary reduces to its top point. Finally, $nR_n$ is a maximum of affine functions of $n$ with nonnegative slopes. Taking the signs of $c$ gives a positive slope when $c\ne0$.
\end{proof}

\ifdefined\alreadyshown\clearpage\fi
\begin{figure}[!ht]
\centering
\includegraphics[width=.98\linewidth]{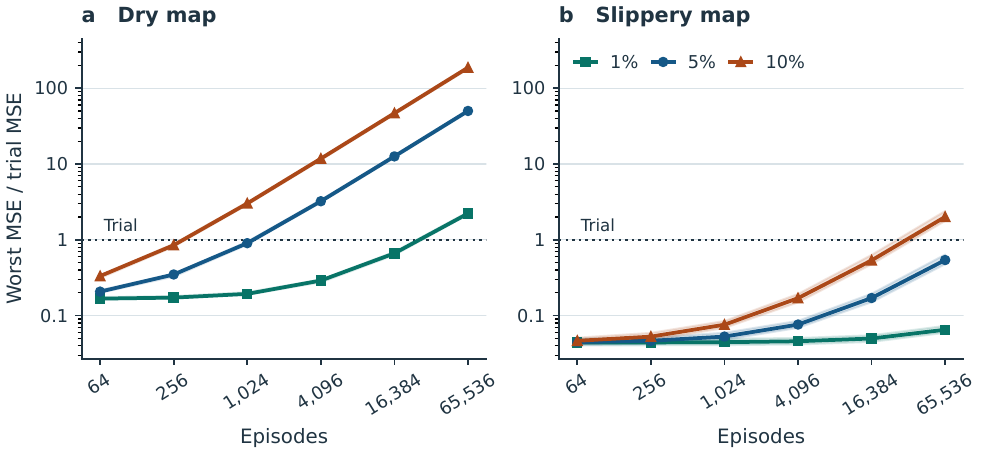}
\caption{When the randomized trial catches up. For the seven-start design, lines show the median ratio of worst mean squared errors over 20 pairs per map, with interquartile bands. Percentages denote transition contamination. Above one, the randomized trial has lower risk. The vertical scale is logarithmic.}
\label{fig:crossover}
\end{figure}

\begin{table}[!ht]
\centering\small
\caption{Number of nominal designs with larger worst mean squared error than the trial, out of 120 per row and sample size. Each pair contributes six correlated comparisons.}
\begin{tabular}{lrrrrrrr}\toprule
Map & Drift (\%) & 64 & 256 & 1,024 & 4,096 & 16,384 & 65,536\\\midrule
Dry & 0 & 0 & 0 & 0 & 0 & 0 & 0 \\
Dry & 1 & 0 & 0 & 0 & 0 & 0 & 120 \\
Dry & 5 & 0 & 0 & 17 & 120 & 120 & 120 \\
Dry & 10 & 0 & 8 & 120 & 120 & 120 & 120 \\
Slippery & 0 & 0 & 0 & 0 & 0 & 0 & 0 \\
Slippery & 1 & 0 & 0 & 0 & 0 & 0 & 0 \\
Slippery & 5 & 0 & 0 & 0 & 0 & 0 & 6 \\
Slippery & 10 & 0 & 0 & 0 & 0 & 6 & 118 \\
 
\bottomrule\end{tabular}
\label{tab:sweep}
\end{table}

Figure~\ref{fig:crossover} shows the reversal for the seven-start design. Table~\ref{tab:sweep} shows that even 1\% drift suffices for the trial to overtake every nominal design on dry terrain by 65,536 episodes. On ice with the same perturbation no crossover occurred within the tested range. A rising ratio can coexist with falling absolute error because the trial continues to improve as the fixed design approaches its bias floor. The calculation uses double precision. We checked the sweep against direct maximization over all edges of 60 four-dimensional reward cubes, including zero components of $a$. Such a check suffices in small dimensions because a linear objective on a cube at fixed $x$ has an optimizer with at most one fractional coordinate.

\section*{Code and Data Availability}
The code and data supporting the findings of this study are available from the author upon reasonable request.

\section*{Declaration of Generative AI Use}
A large language model (LLM) was used to assist with language editing and improving the clarity and readability of the manuscript.

\begingroup\raggedright
\interlinepenalty=10000
\bibliography{references}
\endgroup
\end{document}